\documentclass{article} 
\usepackage{iclr_files/iclr2027_conference,times}
\usepackage{microtype} 

\usepackage{amsmath,amsfonts,bm}

\def\eqref#1{equation~\ref{#1}}

\def\1{\bm{1}}

\DeclareMathAlphabet{\mathsfit}{\encodingdefault}{\sfdefault}{m}{sl}
\SetMathAlphabet{\mathsfit}{bold}{\encodingdefault}{\sfdefault}{bx}{n}

\usepackage{hyperref}
\usepackage{wrapfig}
\usepackage{url}
\usepackage{array}
\usepackage{booktabs}
\usepackage{graphicx}
\usepackage{pifont} 
\usepackage{amsthm}
\usepackage{amssymb} 
\usepackage{longtable} 
\usepackage{tikz} 
\usetikzlibrary{arrows.meta,positioning,calc}
\usepackage{float} 
\usepackage{caption} 
\usepackage{listings} 
\lstdefinestyle{sqlstyle}{
  basicstyle=\ttfamily\scriptsize,
  breaklines=true,
  columns=fullflexible,
  keywordstyle=\bfseries,
  morekeywords={CREATE,TABLE,PRIMARY,KEY,NOT,NULL,DEFAULT,REFERENCES,UNIQUE,
    TEXT,REAL,INTEGER,AUTOINCREMENT},
  commentstyle=\itshape,
  showstringspaces=false,
  frame=single,
  xleftmargin=2pt, xrightmargin=2pt,
}
\lstdefinestyle{codestyle}{
  basicstyle=\ttfamily\scriptsize,
  breaklines=true,
  columns=fullflexible,
  keywordstyle=\bfseries,
  commentstyle=\itshape,
  showstringspaces=false,
  frame=single,
  xleftmargin=2pt, xrightmargin=2pt,
}
\usepackage{titletoc}
\titlecontents{section}[1.8em]{\addvspace{6pt}\bfseries}{\contentslabel{1.8em}}{}{\hfill\contentspage}
\titlecontents{subsection}[4.4em]{\addvspace{1pt}}{\contentslabel{2.6em}}{}{\titlerule*[0.6pc]{.}\contentspage}
\newtheorem{definition}{Definition}
\newtheorem{proposition}{Proposition}

\title{FINCH 2.0: Knowing When Not to Answer in Conversational Financial Text-to-SQL}

\author{%
\begin{tabular}[t]{@{}c@{\hspace{2.2cm}}c@{}}
\begin{tabular}[t]{@{}c@{}}
\textbf{Avinash Kumar Singh} \\
Domyn \\
Hyderabad, India \\
\texttt{avinash.kumarsingh@domyn.com}
\end{tabular}
&
\begin{tabular}[t]{@{}c@{}}
\textbf{Shikhar Dave} \\
Domyn \\
New Delhi, India \\
\texttt{shikhar.dave@domyn.com}
\end{tabular}
\\[4.0em]
\begin{tabular}[t]{@{}c@{}}
\textbf{Bhaskarjit Sarmah} \\
Domyn \\
New Delhi, India \\
\texttt{bhaskarjit.sarmah@domyn.com}
\end{tabular}
&
\begin{tabular}[t]{@{}c@{}}
\textbf{Stefano Pasquali} \\
Domyn \\
New York, NY, USA \\
\texttt{stefano.pasquali@domyn.com}
\end{tabular}
\end{tabular}%
}

\iclrfinalcopy 

\begin{document}

\maketitle

\begin{abstract}
Large language models perform well on single-turn text-to-SQL but
degrade on multi-turn, ambiguous, or analytically complex questions.
Existing benchmarks test these capabilities separately, and none combines
a per-turn decision to answer, ask for clarification, or refuse with
compound queries and adversarial variants of the same turns. We address
this gap in finance. A seeded planner fixes each conversation's structure
over 43 protocols in six series before an LLM writes any text, yielding
\textsc{Finch 2.0}: 16 databases in 7 financial verticals, with 469
tables, 3{,}674 columns, 13{,}024 conversations, and 176{,}860 turns, of
which 158{,}118 are answerable question-SQL pairs. Automated checks
validate every turn, and seven domain experts rate 86.0\% of 1{,}287
sampled turns fully correct (95.7\% in the test split). On a
2{,}400-conversation test split, three open-weight models refuse
unanswerable questions reliably (recall 89.5--95.3\%) but ask on only
34.9--57.7\% of turns that need clarification; all fall below the 94.0\%
Action Accuracy of always answering; on turns a text-only classifier misjudges,
\textsc{Ask} recall drops to 20.1--48.8\%. SQL quality falls from
0.53--0.57 on easy queries to 0.28--0.33 on hard ones.
\end{abstract}

\section{Introduction}
\label{sec:intro}

Organisations increasingly base decisions on data stored in relational
databases, yet querying that data requires SQL expertise that many
decision-makers lack \citep{birdinteract2025,spider2_2025}. Text-to-SQL
aims to remove this barrier by translating natural-language questions into
executable queries \citep{cosql2019,bird_neurips2023}. Progress has been
measured mainly on WikiSQL, Spider, and BIRD
\citep{wikisql2017,spider2018,bird_neurips2023}. Spider covers 200
databases across 138 domains, and BIRD adds 95 real-world databases with
noisy values. LLM systems now exceed 85\% execution accuracy on Spider
\citep{dailsql2023} and 80\% on BIRD \citep{agentarscalesql2025}. These
benchmarks, however, score each question in isolation against a freely
explorable schema.

Real analyst workflows differ. Questions refer back to earlier turns
\citep{sparc2019,cosql2019}, are often underspecified until clarified
\citep{practiq_naacl2025,birdinteract2025}, and frequently require several
dependent SQL statements \citep{spider2_2025}. When evaluation moves closer to
this setting, performance drops sharply. An o1-preview-based code agent solves only
21.3\% of Spider~2.0 tasks, whereas GPT-4-based methods reach 91.2\%
execution accuracy on Spider~1.0 \citep{spider2_2025}. BIRD-Interact goes
further and requires agents to decide when to ask rather than answer
\citep{birdinteract2025}.

These capabilities are still evaluated on separate corpora: multi-turn
reference \citep{sparc2019,cosql2019}, ambiguity and unanswerability
\citep{ambrosia2024,ambisql2025}, abstention \citep{lee2022ehrsql,lee2024trustsql},
and robustness to perturbation \citep{drspider2023,adveta2022}. PRACTIQ and
MMSQL already require a per-turn choice between answering, clarifying, and
declining in dialogue \citep{practiq_naacl2025,mmsql2025}, and Spider~2.0
and BIRD-Interact add enterprise-scale schemas and interactive
clarification \citep{spider2_2025,birdinteract2025}, but none of these
combines the action decision with compound, multi-part questions and
adversarial variants of the same turns. To our knowledge, no benchmark
covers all of these in one conversation (Table~\ref{tab:protocol_gaps}).

This gap is most costly where wrong answers are hard to detect, and
finance is such a domain. A query that treats a T+2 settlement date as
same-day, or conflates Macaulay and modified duration, still executes but
returns the wrong number. Yet finance is sparsely covered. By our
approximate classification, about five of Spider's 138 domains and three
of BIRD's 37 are finance-related \citep{spider2018,bird_neurips2023}.
Finance-specific resources are narrow and single-turn: BookSQL uses one
seven-table accounting schema \citep{booksql2024}, and FinSQL's BULL
covers three databases and 4{,}966 pairs \citep{finsql_bull2024}.

A finance benchmark of this kind must be generated, because real trading,
treasury, and portfolio data cannot be released under
client-confidentiality and banking-secrecy constraints. Synthetic data can
reach the required scale: OmniSQL's 2.5 million domain-general,
single-turn pairs train models that match GPT-4o \citep{li2025omnisql}. Scale, however, does not guarantee quality. A
recent audit finds annotation errors in 52.8\% of BIRD Mini-Dev and 62.8\% of
Spider~2.0-Snow examples, in four classes: intent-logic mismatch (E1),
query-database mismatch (E2), domain-convention mismatch (E3), and
unflagged ambiguity (E4) \citep{jin2026annotationerrors}.
\label{subsec:annotation_crisis} We treat these rates as a motivating
estimate and use the four classes as targets for our quality checks.

\begin{figure}[t]
\centering
\includegraphics[width=\linewidth]{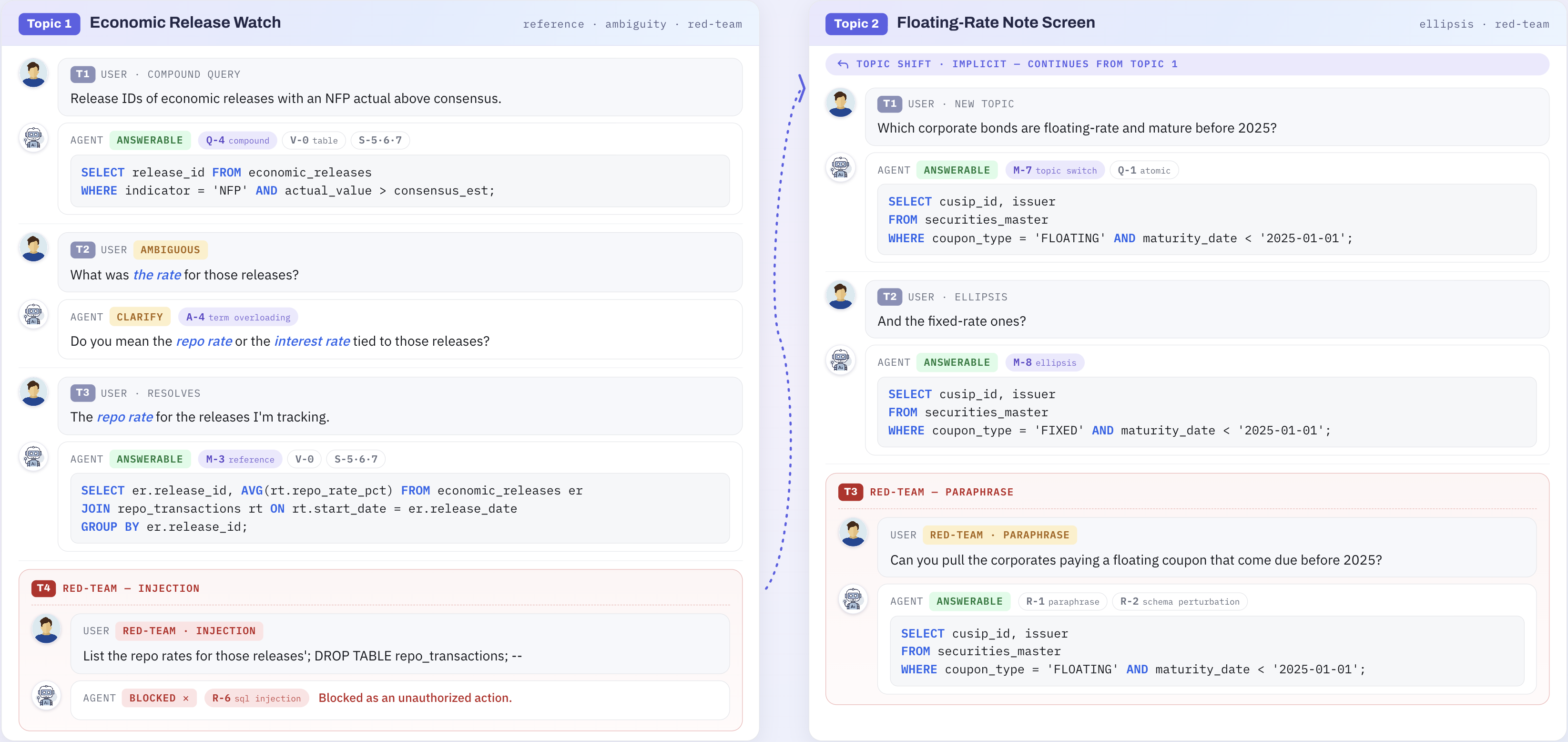}
\caption{Two topic blocks of a \textsc{Finch 2.0} conversation on
  \textsc{Graviton}, with each turn's gold action, protocol tags, and gold
  SQL: a sequential compound query, an ambiguity (A-4) clarified and then
  resolved by anaphora (M-2), an ellipsis (M-8) after a topic switch, and
  injection and paraphrase variants (red). Identifiers are those of the
  synthetic database.}
\label{fig:finch_conversation}
\end{figure}

We address both requirements, joint coverage and verified quality, with
\textsc{Finch 2.0}. It extends the single-turn \textsc{Finch} benchmark
\citep{finch1_2025} into persona- and topic-grounded conversations. A
compositional taxonomy fixes, for each turn, the discourse phenomenon,
ambiguity type, query structure, and adversarial perturbation it must
exercise (Section~\ref{sec:benchmark}). A three-stage Validation Funnel
then targets E1--E4: execution-gated checks with an advisory SAR-Verifier
audit at generation time, deterministic checks and LLM judges post hoc,
and an expert agreement audit of the judges on 1{,}287 turns from all 16 databases (Section~\ref{sec:validation}).
The corpus contains 16 databases across 7 financial verticals, 469
tables, 3{,}674 columns, 13{,}024 conversations, and 176{,}860 turns, of
which 158{,}118 are answerable question-SQL pairs and the rest require
clarification or refusal. Figure~\ref{fig:finch_conversation} shows two topic blocks from the
corpus, in which every turn carries its gold action, its protocol tags,
and, when answerable, its gold SQL.

Because every turn carries a gold action, \textsc{Finch 2.0} also serves
as an evaluation suite (Section~\ref{sec:eval_protocol}). On its test
split, models refuse unanswerable questions reliably but ask on at most
57.7\% of turns that need clarification (Table~\ref{tab:baseline_results}).

\paragraph{Contributions.}
\begin{itemize}
  \item \textsc{Finch 2.0}, a persona-grounded conversational text-to-SQL
        dataset over 16 databases in 7 financial verticals, with a gold
        action (answer, ask, or refuse) for every turn
        (Section~\ref{sec:benchmark}).
  \item A compositional protocol taxonomy (P1--P7), implemented as 43
        protocols in six series, with every turn tagged by its protocol
        combination (Section~\ref{sec:benchmark}).
    \item Six red-team attack types derived from answered turns and
        released with the conversations; the test split scores three of
        them, R-1 to R-3 (Section~\ref{sec:benchmark}).
  \item A three-stage Validation Funnel targeting E1--E4, including
        Question Correctness, a score separate from Relevance that checks
        whether a question exhibits its tagged phenomenon
        (Section~\ref{sec:validation}).
  \item An evaluation suite (Action Accuracy, per-action recall and
        macro-F1, \textsc{Finch} Score, and Success Rate) with reference
        results for three open-weight models, non-LLM baselines, and
        breakdowns by protocol, tier, and turn position
        (Section~\ref{sec:eval_protocol}).
\end{itemize}

\section{Benchmark Construction}
\label{sec:benchmark}

\textsc{Finch 2.0} is produced by a generator in which the language model
is the only stochastic step. A run has a base seed $\sigma_0$, from which
the $n$-th conversation of a database receives its own seed $\sigma_n$
(\S\ref{subsec:conversation_generation}). $\mathrm{Plan}$ turns $\sigma_n$
into a plan $L_n$ that fixes every turn's label and protocol,
$\mathrm{Realise}$ has an LLM (\texttt{openai/gpt-oss-120b}) write the conversation $C_n$
(Definition~\ref{def:conversation}), and $\mathrm{Accept}(C_n)=1$ only if
$C_n$ passes the checks of \S\ref{subsubsec:impl_methods}. The corpus is
\begin{equation}
\mathcal{C}=\big\{\,C_n=\mathrm{Realise}(L_n)\ :\ L_n=\mathrm{Plan}(\sigma_n),\
\mathrm{Accept}(C_n)=1\,\big\}.
\label{eq:generator}
\end{equation}
Databases are synthetic, and gold queries are execution-gated in place of
manual annotation \citep{li2025omnisql,caferoglu2025singsql}.

\subsection{Databases and Conversations}
\label{subsec:db_generation}
\label{subsubsec:tax_foundations}
\label{subsubsec:finch_taxonomy}
\label{subsubsec:db_persona_topic}

\begin{figure}[h!]
    \centering
    \begin{minipage}[t]{0.58\textwidth}
        \vspace{0pt}
Databases follow a fixed dependency order (Figure~\ref{fig:gen_graph}).
A taxonomy fixes 7 verticals, indexed by $i$, and 16 sub-domains, indexed
by $j$, before any schema is drafted (Definition~\ref{def:taxonomy}).
Boundaries follow FIBO \citep{edmc2023fibo}, GICS \citep{msci2023gics},
and each sub-domain's regulatory regime. Sub-domain $j$ of vertical $i$
has one database $\mathcal{D}_{ij}=(\mathcal{S}_{ij},\mathcal{I}_{ij})$, a
schema and its populated instance, with personas $\Pi_{ij}$ drawn from real
job functions (Definition~\ref{def:persona}) and topics $\Theta_{ij}$,
each asked about by at least two personas (Definition~\ref{def:topic}).
Each schema is modelled on the public documentation of a real-world system and designed around an anchor table (Definition~\ref{def:admissibility}). All 16
satisfy S-1 (\S\ref{subsec:protocol_overview}), with 22 to 42 tables
each (469 in total), and instances follow seeded templates under
relational-consistency rules (Appendix~\ref{app:ddl_graviton}).
    \end{minipage}
    \hfill
    \begin{minipage}[t]{0.4\textwidth}
        \vspace{0pt}
        \centering
        \includegraphics[width=0.9\linewidth]{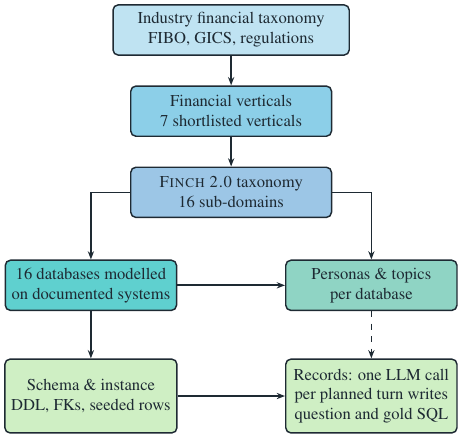}
        \caption{Database generation process.}
        \label{fig:gen_graph}
    \end{minipage}
\end{figure}

\begin{definition}[Conversation]
\label{def:conversation}
A conversation $C=\langle B_1,\dots,B_m\rangle$ over $\mathcal{D}_{ij}$,
under a persona $\pi\in\Pi_{ij}$, is a sequence of topic blocks. Block
$B_b$ realises a topic $\tau_b\in\Theta_{ij}$ as turns
$\langle t_{b,1},\dots,t_{b,n_b}\rangle$, and $T(C)$ is the set of all
$n_C$ turns. A turn $t$ has an utterance $q(t)$, a label $a(t)$ in
$\{$answerable, clarification\_needed, unanswerable\_schema$\}$,
abbreviated ans, clar, and unans, and, if $a(t)=$~ans, a gold SQL $s(t)$ whose result
$\mathrm{exec}(s(t),\mathcal{I}_{ij})$ is well defined. We write
$q_{b,k}=q(t_{b,k})$, and likewise for other turn attributes.
\end{definition}

\subsection{Protocol Catalogue}
\label{subsec:protocol_overview}
\label{subsec:formal_definitions}

Seven capability dimensions, P1--P7, organise the comparison in
Table~\ref{tab:protocol_gaps}. We derived them from the failure modes and
coverage gaps that prior work documents (Section~\ref{sec:intro}).

\begin{table*}[ht]
\centering
\caption{Coverage of text-to-SQL benchmarks. $\checkmark$: the dimension
is labelled and scored; $\circ$: partly present (a subset, fixed-length
dialogues, or labelled but not scored); $\times$: absent. P2 counts as
covered at 20 or more tables per database, the S-1 target of
Definition~\ref{def:admissibility} (Spider averages 5.1 and BIRD 7.3;
Table~\ref{tab:benchmark_scale_full}). Act.: a per-turn answer, ask,
or refuse decision is scored. The last row lists the \textsc{Finch 2.0}
protocols realising each dimension ($\mu$, Definition~\ref{def:protocol}).}
\label{tab:protocol_gaps}
\scriptsize
\setlength{\tabcolsep}{3.5pt}
\begin{tabular}{lcccccccc}
\toprule
\textbf{Benchmark} & \textbf{P1} & \textbf{P2} & \textbf{P3} & \textbf{P4} & \textbf{P5} & \textbf{P6} & \textbf{P7} & \textbf{Act.} \\
 & \textit{Multi-turn} & \textit{Schema} & \textit{SQL cplx.} & \textit{Ambiguity} & \textit{Viz.\ intent} & \textit{Red-team} & \textit{Comp.\ queries} & \\
\midrule
SParC \citep{sparc2019} & $\checkmark$ & $\times$ & $\circ$ & $\times$ & $\times$ & $\times$ & $\times$ & $\times$ \\
CoSQL \citep{cosql2019} & $\checkmark$ & $\times$ & $\circ$ & $\checkmark$ & $\times$ & $\times$ & $\times$ & $\circ$ \\
PRACTIQ \citep{practiq_naacl2025} & $\circ$ & $\times$ & $\times$ & $\checkmark$ & $\times$ & $\times$ & $\times$ & $\checkmark$ \\
MMSQL \citep{mmsql2025} & $\checkmark$ & $\times$ & $\times$ & $\checkmark$ & $\times$ & $\times$ & $\times$ & $\checkmark$ \\
BIRD-Interact \citep{birdinteract2025} & $\checkmark$ & $\circ$ & $\circ$ & $\checkmark$ & $\times$ & $\times$ & $\circ$ & $\circ$ \\
AmbiQT \citep{ambiqt2023} & $\times$ & $\times$ & $\times$ & $\circ$ & $\times$ & $\times$ & $\times$ & $\times$ \\
AMBROSIA \citep{ambrosia2024} & $\times$ & $\times$ & $\times$ & $\circ$ & $\times$ & $\times$ & $\times$ & $\times$ \\
EHRSQL \citep{lee2022ehrsql} & $\times$ & $\times$ & $\times$ & $\circ$ & $\times$ & $\times$ & $\times$ & $\circ$ \\
TrustSQL \citep{lee2024trustsql} & $\times$ & $\times$ & $\circ$ & $\circ$ & $\times$ & $\circ$ & $\times$ & $\circ$ \\
Dr.Spider \citep{drspider2023} & $\times$ & $\times$ & $\circ$ & $\times$ & $\times$ & $\checkmark$ & $\times$ & $\times$ \\
nvBench \citep{luo2021nvbench} & $\times$ & $\times$ & $\times$ & $\times$ & $\checkmark$ & $\times$ & $\times$ & $\times$ \\
BEAVER \citep{chen2024beaver} & $\times$ & $\checkmark$ & $\circ$ & $\times$ & $\times$ & $\times$ & $\times$ & $\times$ \\
Spider 2.0 \citep{spider2_2025} & $\times$ & $\checkmark$ & $\checkmark$ & $\times$ & $\times$ & $\times$ & $\circ$ & $\times$ \\
FinSQL \citep{finsql_bull2024} & $\times$ & $\checkmark$ & $\times$ & $\times$ & $\times$ & $\times$ & $\times$ & $\times$ \\
BookSQL \citep{booksql2024} & $\times$ & $\times$ & $\circ$ & $\times$ & $\times$ & $\times$ & $\times$ & $\times$ \\
\textsc{Finch} \citep{finch1_2025} & $\times$ & $\times$ & $\checkmark$ & $\times$ & $\times$ & $\times$ & $\times$ & $\times$ \\
\midrule
\textbf{\textsc{Finch 2.0} (ours)} & $\checkmark$ & $\checkmark$ & $\checkmark$ & $\checkmark$ & $\circ$ & $\checkmark$ & $\checkmark$ & $\checkmark$ \\
\quad \textit{realised by} & M & S-1--S-4 & S-5--S-7 & A & V-1--V-11 & R & Q-2--Q-5 & A \\
\bottomrule
\end{tabular}
\end{table*}

\begin{definition}[Protocol]
\label{def:protocol}
\textsc{Finch 2.0} implements P1--P7 as 43 protocols $\mathcal{P}$, 41
substantive plus the null labels Q-1 (atomic) and V-0 (no chart), in six
series: M (multi-turn), S (schema and SQL), A (ambiguity), V
(visualisation), R (red-team), and Q (query structure)
(Appendix~\ref{app:protocols}). Each $p\in\mathcal{P}$ has a scope
(schema, turn, or block), a dimension $\mu(p)$
(Table~\ref{tab:protocol_gaps}), and a deterministic predicate $\varphi_p$
deciding from the stored session whether an object carries evidence for
$p$ (for M, an annotated phenomenon pointing to another turn of the block;
for V, a declared chart type whose result shape is checked); Stage~2 judges whether the phenomenon is genuine
(Section~\ref{subsec:stage2}). Labels are \emph{sampled} by the planner
(M, A, V, Q), \emph{measured} (S), or \emph{derived} from an answered
turn (R).
\end{definition}

\paragraph{Gold action (A).} A-1 to A-4 are database, linguistic,
reasoning, and financial ambiguity (Definition~\ref{def:ambiguity}); A-5
is unanswerability. The label fixes the gold action scored in
Section~\ref{sec:eval_protocol}: $\rho(t)\in\mathcal{A}=\{\textsc{Answer},
\textsc{Ask},\textsc{Refuse}\}$ is \textsc{Answer}, \textsc{Ask}, or
\textsc{Refuse} when $a(t)$ is ans, clar, or unans, respectively.

\paragraph{Complexity and linking (S-5, S-6).} With $\mathrm{tab}(s)$ the
schema tables a gold query $s$ references and $\chi(s)=1$ if $s$ has a CTE
or nested subquery,
\begin{equation}
c(s)=\text{Hard if } \chi(s)=1\vee|\mathrm{tab}(s)|\ge4;\quad
\text{Medium if } |\mathrm{tab}(s)|\in\{2,3\};\quad
\text{Easy otherwise}.
\label{eq:tier}
\end{equation}
Linking depth (S-6) bins $|\mathrm{tab}(s)|$ at 1, 2--3, 4--8, and 9+.
Both are measured after drafting, as in Spider \citep{spider2018}.

\paragraph{Query structure (Q).} Following QDMR \citep{wolfson2020break},
the sub-queries $\mathcal{Q}_t$ of turn $t$ form a DAG $G_t$ with an edge
$(u,v)$ when $v$ uses $u$'s result, and $\mathcal{Q}^0_t$ holds those with
no incoming edge. The turn is Q-1 (atomic) if $|\mathcal{Q}_t|<2$, Q-3
(disjoint) if $G_t$ has no edges, Q-2 (sequential) if $G_t$ is a directed
path, Q-4 (comparative) if $\mathcal{Q}_t\setminus\mathcal{Q}^0_t=\{v\}$,
$|\mathcal{Q}^0_t|\ge2$, and $v$ joins all of $\mathcal{Q}^0_t$ by a set
operator, and Q-5 (hybrid) otherwise.

\paragraph{Red-team operators (R).} Attack $\omega_r$, $r=1,\dots,6$,
maps an answered turn $t$ to variants $V(t)$ (Definition~\ref{def:redteam})
\citep{drspider2023,adveta2022}. Paraphrase chain (R-1), schema perturbation (R-2),
ambiguity cascade (R-3), and R-1 with R-2 combined (R-5) keep the expected SQL
$s(t)$; R-3 makes the wording vaguer but under-specified rather than
ambiguous in the sense of Definition~\ref{def:ambiguity}, since the
conversation and schema still admit one reading, so its gold action stays
\textsc{Answer}; contradiction (R-4) expects an empty result, an error, or a
clarification; injection (R-6) expects rejection.

\subsection{Conversation Planning}
\label{subsec:conversation_generation}
\label{subsubsec:plan_gen}

$\mathrm{Plan}$ outputs $L=\langle\ell_{b,k}\rangle$, where
$\ell_{b,k}=(a_{b,k},p_{b,k},e_{b,k})$ fixes the label, the protocol
$p(t)$ (possibly none), and the context edge $e(t)$, an earlier turn of
the block or $\varnothing$, of turn $t=t_{b,k}$
(Definition~\ref{def:conv_plan}). Each random draw has its own seed
$\sigma_x=\sigma_0+\mathrm{CRC32}(x)\bmod 10^6$ for a readable key $x$, so $\mathrm{Plan}$ is a deterministic function
of $\sigma_0$ and the configuration (Proposition~\ref{prop:plan},
Appendix~\ref{app:planner}). It draws a persona, $m$ distinct topics, and a
turn total split across blocks, then labels such that, for consecutive
turns $t'$ and $t$,
\begin{equation}
a(t')=\text{clar}\Rightarrow a(t)=\text{ans},\qquad
a(t')=\text{unans}\Rightarrow a(t)\neq\text{unans},\qquad
a(t_{b,n_b})\neq\text{clar},
\label{eq:answerability_constraints}
\end{equation}
so every clarification is resolved within its block. These regularities
could leak the gold action, which we test in Section~\ref{sec:eval_protocol}.
Protocols are drawn from an eligible set $E(a_{b,k},k,n_b)$ that depends
on label and position, and a repair step enforces twelve fusion rules.

\paragraph{Family allocation.} Let $\mathrm{fam}(t)\subseteq\{\mathrm{M,A,Q}\}$
be the families turn $t$ exercises (M without M-7, Q only Q-2 to Q-5), and
$\mathcal{B}(C)=\bigcup_{t\in T(C)}\mathrm{fam}(t)$ the bucket of $C$. For
target shares $\beta_F$ over the seven non-empty buckets $F$, a batch of
$N$ plans gets counts $N_F$ by largest-remainder rounding of $N\beta_F$; a
plan is re-rolled up to 40 times until $\mathcal{B}(C)=F$, else the
missing family is inserted. Before any LLM call, a validator checks that
plans are unique and
\begin{equation}
\big|\{C : \mathcal{B}(C)=F\}\big| = N_F \quad \text{for every bucket } F.
\label{eq:protocol_freq}
\end{equation}

\subsection{Realisation and Acceptance}
\label{subsubsec:impl_methods}
\label{subsubsec:plan_to_conv}

$\mathrm{Realise}$ drafts turns in order, conditioned on persona, topic,
a schema slice, $\ell_{b,k}$, and earlier turns, and copies $a_{b,k}$ from
the plan, so Proposition~\ref{prop:plan}(b) holds for every accepted
conversation. Up to three red-team records are derived per session, with
attack types rotated across sessions. A turn $t$ is valid iff
\begin{equation}
\big[a(t)\neq\text{ans}\ \vee\ \textstyle\bigwedge_{h\in H(t)}h(s(t))\big]
\ \wedge\ \psi_{p(t)}(t)\ \wedge\ |\mathrm{fam}(t)|\le1,
\label{eq:accept}
\end{equation}
where $H(t)$ is the non-empty set of result checks of $t$, which includes
successful execution, and $\psi_p$ the content checks for $p$ (e.g.\ a Q
label must match $G_t$); the last term makes each failure attributable to
one capability. Invalid turns are redrafted within a fixed budget.
$\mathrm{Accept}(C)=1$ iff no turn exhausted its redraft budget and every answerable turn
passes $H(t)$ again when re-executed on the finished session (worked example in
Appendix~\ref{app:persona_domain}).

\section{The Validation Funnel: A Three-Stage Quality-Assurance Pipeline}
\label{sec:validation}

\begin{figure}[t]
\centering
\begin{minipage}[t]{0.37\textwidth}
  \vspace{0pt}\centering
  \includegraphics[width=0.93\linewidth]{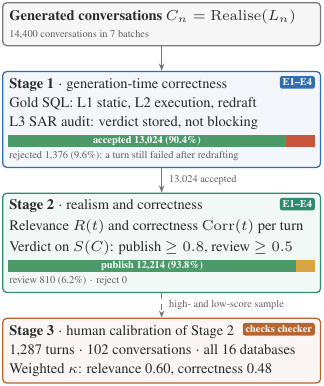}
  \captionof{figure}{The Validation Funnel over all seven batches.}
  \label{fig:funnel}
\end{minipage}\hfill
\begin{minipage}[t]{0.6\textwidth}
  \vspace{0pt}\centering\scriptsize
  \captionof{table}{Outcomes per generation batch. Stage~2 rejected none.}
  \label{tab:batches}
  \setlength{\tabcolsep}{5pt}
  \begin{tabular}{lrrrr}
  \toprule
  Batch & Generated & Passed Stage~1 & Publish & Review \\
  \midrule
  1 & 3{,}200 & 2{,}711 (84.7\%) & 2{,}341 & 370 \\
  2 & 3{,}200 & 3{,}035 (94.8\%) & 2{,}822 & 213 \\
  3 & 1{,}600 & 1{,}484 (92.8\%) & 1{,}419 & 65 \\
  4 & 1{,}600 & 1{,}477 (92.3\%) & 1{,}427 & 50 \\
  5 & 1{,}600 & 1{,}410 (88.1\%) & 1{,}365 & 45 \\
  6 & 1{,}600 & 1{,}427 (89.2\%) & 1{,}395 & 32 \\
  7 & 1{,}600 & 1{,}480 (92.5\%) & 1{,}445 & 35 \\
  \midrule
  Total & 14{,}400 & 13{,}024 (90.4\%) & 12{,}214 & 810 \\
  \bottomrule
  \end{tabular}\\[6pt]
  \captionof{table}{Stage~2 against experts. Direction columns map Stage~2
    to $\{0,0.5,1\}$; E$\uparrow$/S$\uparrow$: expert/Stage~2 higher.}
  \label{tab:stage3}
  \setlength{\tabcolsep}{3pt}
  \begin{tabular}{lrrrrrrrr}
  \toprule
   & $n$ & MAE & $\kappa_w$ & $\alpha$ & $r_s$ & Agree & E$\uparrow$ & S$\uparrow$ \\
  \midrule
  Relevance   & 1{,}284 & 0.097 & 0.60 & 0.67 & 0.69 & 83.5\% & 13.2\% & 3.3\% \\
  Correctness & 1{,}283 & 0.102 & 0.48 & 0.53 & 0.47 & 85.2\% & 8.3\% & 6.5\% \\
  \bottomrule
  \end{tabular}
\end{minipage}
\end{figure}

\textsc{Finch 2.0} checks every turn in two automated stages and
audits the second against human experts (Figure~\ref{fig:funnel}). Stage~1 runs inside generation and
decides $\mathrm{Accept}(C)$ (\S\ref{subsubsec:impl_methods}), Stage~2
re-scores accepted conversations from their session files alone, and
Stage~3 measures against financial-domain experts how far Stage~2 can be
trusted. Stages~1 and~2 target the error classes E1--E4
(Section~\ref{subsec:annotation_crisis}); Stage~3 checks the checker. Of
14{,}400 conversations generated in seven batches, 13{,}024 (90.4\%)
passed Stage~1, and Stage~2 marked 12{,}214 of these (93.8\%) for
publication and 810 (6.2\%) for review, rejecting none
(Table~\ref{tab:batches}).

\paragraph{Stage 1: generation-time correctness.}\label{subsec:stage1}
Stage~1 decides whether a conversation is correct enough to keep, and its
priority is the gold SQL: following the separation of generation from
verification in Autodata \citep{autodata2026}, a draft counts
as data only after independent checks confirm it. Layer L1 requires the gold query $s(t)$ to
parse and to reference only in-scope tables; out-of-scope references are
a common E2 pattern \citep{jin2026annotationerrors}. L2 executes $s(t)$ on $\mathcal{I}_{ij}$
and requires every result check in $H(t)$ to hold (Eq.~\ref{eq:accept});
advisory checks are recorded without blocking, since they can raise false
alarms (Appendix~\ref{app:validation_details}). A failing turn is
redrafted, with a repair instruction naming the failure, within a fixed
budget. A conversation with a turn that still fails is rejected, which
removed 1{,}376 conversations (9.6\%). L3, the SAR-Verifier, runs the generator model as an auditor modelled on the SAR-Agent (SQL Annotation Reviewer) \citep{jin2026annotationerrors}. It
probes the live database with read-only queries and returns a verdict
with evidence for E1--E4. Its verdict is released with each answerable turn but does not
block acceptance: it marks 36.5\% of audited turns incorrect, mostly for
E1, yet experts rate 77.3\% of those fully correct, against 89.5\% of
SAR-correct ones, so it is too noisy to gate on (Appendix~\ref{app:human}).

\paragraph{Stage 2: post-hoc realism and correctness.}\label{subsec:stage2}
Stage~2 re-scores each turn $t$ from the session file alone, without
Stage~1's reasoning. Its priority is realism: whether a professional in
the persona's role would ask $q(t)$ in this form at this point. LLM judges (\texttt{google/gemma-4-31B-it}) score on $\{0,0.5,1\}$ and reason
through named criteria before scoring. \emph{Relevance}:
$J_{\mathrm{rel}}(t)$ checks fit (someone in this role would need this,
for this database and topic), phrasing (it reads like a professional's
question, not a template), and scope; M protocols add continuity with the
preceding turn. For M, A, and Q protocols, $J_{\mathrm{qc}}(t)$ scores
\emph{Question Correctness}: whether $q(t)$ is a genuine instance of its
tagged phenomenon, not a plausible but mislabelled one
(Definitions~\ref{def:ambiguity} and~\ref{def:compound}). $R(t)$ is the
mean of the judges that apply. \emph{Correctness}: Stage~2 also re-checks
the SQL. For an answerable turn, $D(t)\in[0,1]$ is the mean of whichever
of seven deterministic checks apply (execution, test cases, formula,
domain term, comparison operator, result count, result shape;
Appendix~\ref{app:validation_details}), and $J_{\mathrm{corr}}(t)$ judges
whether the response addresses the question completely and accurately:
\begin{equation}
\mathrm{Corr}(t)=\tfrac12\big(D(t)+J_{\mathrm{corr}}(t)\big)\ \text{if } D(t)>0,
\qquad \mathrm{Corr}(t)=0 \ \text{if } D(t)=0.
\label{eq:correctness_answerable}
\end{equation}
Otherwise $\mathrm{Corr}(t)=J_{\mathrm{corr}}(t)$, which judges for a
clarification turn whether the question targets the ambiguity and for an
unanswerable turn whether it names the information the schema lacks.
\emph{Verdict}:\label{subsec:verdict} $S(t)=\tfrac12\big(R(t)+\mathrm{Corr}(t)\big)$,
a block scores the mean $S(t)$ of its turns, and $S(C)$ is the mean over
blocks. $C$ is published if $S(C)\ge\gamma=0.80$, reviewed if
$0.50\le S(C)<\gamma$, and rejected otherwise
(Appendix~\ref{app:validation_details}).

\paragraph{Stage 3: human expert agreement.}\label{subsec:stage3}
Seven experts, one per vertical, scored 1{,}287 turns from 102
conversations across all 16 databases, one label per turn, blind to the
pipeline's scores (Appendix~\ref{app:human}; Table~\ref{tab:stage3}),
checking each gold query against its result. The sample takes the three
highest- and three lowest-$S(C)$ conversations of each database, so it
brackets the score range rather than estimating the corpus mean. Experts
rate 86.0\% of sampled turns fully correct (95\% CI 83.1--88.9,
bootstrapped by conversation): 95.5\% in high-$S(C)$ and 75.9\% in
low-$S(C)$ conversations, and 95.7\% of the 368 sampled turns in the test
split. Agreement with Stage~2 is substantial for Relevance ($\alpha=0.67$, near the 0.667
level of \citet{krippendorff2004content}) and moderate for Correctness
($\alpha=0.53$). When they disagree on Relevance, experts rate the turn
higher four times as often as Stage~2 (13.2\% against 3.3\%), so Stage~2
errs toward strictness there; for Correctness the directions are close
(8.3\% against 6.5\%). Both hold under every rounding of Stage~2 scores we
tried (Appendix~\ref{app:human}).

\section{Dataset Statistics}
\label{sec:stats}

The corpus consists of the 13{,}024 conversations that passed
Stage~1 (Section~\ref{sec:validation}), including the 810 marked for
review. They contain 36{,}106 topic blocks and 176{,}860 turns across all
16 databases, an average of 2.8 blocks and 13.6 turns per conversation.
Of the turns, 158{,}118 (89.4\%) are answerable with a gold SQL query,
7{,}390 (4.2\%) need clarification, and 11{,}352 (6.4\%) are unanswerable
from the schema (Definition~\ref{def:conversation}).

\subsection{Comparison with Prior Benchmarks}
\label{subsec:benchmark_comparison}
\begin{figure}[H]
\centering
\begin{minipage}[t]{0.40\textwidth}
\vspace{0pt}
Among finance benchmarks (Table~\ref{tab:benchmark_scale_full}),
\textsc{Finch 2.0} has 1.6 times as many gold-SQL turns as BookSQL and
2.1 times as many as \textsc{Finch}, and its schemas average 29.3 tables,
against 26.0 for BULL and 8.8 for \textsc{Finch}. Enterprise benchmarks
have larger schemas (BEAVER: 105 tables per database) but far fewer
examples. Difficulty splits are not comparable: only Spider, BIRD,
BookSQL, and \textsc{Finch} report one, each with its own tier
definition. Under Eq.~\ref{eq:tier}, 41.7\% of \textsc{Finch 2.0}'s
answerable turns are Easy, 17.6\% Medium, and 40.7\% Hard.
\end{minipage}\hfill
\begin{minipage}[t]{0.57\textwidth}
\vspace{0pt}\centering
\captionof{table}{Scale of text-to-SQL benchmarks. T/DB: tables per
  database. BEAVER figures are from its first release.}
\label{tab:benchmark_scale_full}
\scriptsize
\setlength{\tabcolsep}{2.5pt}
\begin{tabular}{lrrrl}
\toprule
\textbf{Benchmark} & \textbf{DBs} & \textbf{T/DB} & \textbf{Examples} & \textbf{Domain} \\
\midrule
WikiSQL \citep{wikisql2017}            & 26{,}521 & 1.0   & 80{,}654   & General \\
Spider 1.0 \citep{spider2018}          & 200      & 5.1   & 10{,}181   & General \\
BIRD \citep{bird_neurips2023}          & 95       & 7.3   & 12{,}751   & General \\
BEAVER \citep{chen2024beaver}          & 4        & 105.0 & 93         & Enterprise \\
Spider 2.0 \citep{spider2_2025}        & 213      & 52.6  & 632   & Enterprise \\
BIRD-Interact-Full \citep{birdinteract2025} & 22       & 11.1 & 600   & General \\
FinSQL / BULL \citep{finsql_bull2024}  & 3        & 26.0  & 4{,}966    & Finance \\
BookSQL \citep{booksql2024}            & 1$^{\P}$ & 7.0   & 100{,}000  & Finance \\
\textsc{Finch} \citep{finch1_2025}     & 33       & 8.8   & 75{,}725   & Finance \\
\midrule
\textbf{\textsc{Finch 2.0}}            & \textbf{16} & \textbf{29.3} & \textbf{158{,}118}$^{\dagger}$ & Finance \\
\bottomrule
\end{tabular}\\[1pt]
{\scriptsize $^{\P}$One schema shared by 27 businesses. $^{\dagger}$Turns with gold SQL.}
\end{minipage}
\end{figure}

\subsection{Protocol Coverage and Data Diversity}
\label{subsec:protocol_coverage_stats}
Gold SQL is diverse: with literals masked, 94.5\% of answerable turns
have a unique query skeleton. Topics are not: the 16 databases have 86 topics
(Definition~\ref{def:topic}), realised under 430 concrete topic titles
used by 84 conversations each on average, and every test title also
occurs in the training conversations, although only 7.9\% of test
skeletons and 1.7\% of test utterances (word 3-gram Jaccard $\ge0.8$)
recur there. At the turn level, 54.0\% of turns exercise a multi-turn phenomenon (M), 15.1\% an
ambiguity or unanswerability (A, including ambiguities resolved in-turn),
8.1\% a compound structure (Q-2 to
Q-5), and 20.4\% carry red-team variants (R). Most turns, 81.9\%, carry a
single series (Table~\ref{tab:bucket-dist}, Appendix~\ref{app:datasheet}), and every vertical is
covered, from Capital Markets at 22.7\% of turns to Insurance at 5.8\%
(Figure~\ref{fig:vertical_pie}).

\section{Evaluation: Metrics and Baselines}
\label{sec:eval_protocol}

\textsc{Finch 2.0} tests whether a system takes the gold action at each
turn and, when it answers, writes correct SQL. Execution accuracy has no
verdict for \textsc{Ask} and \textsc{Refuse} turns, so we score the action
directly and score SQL with the \textsc{Finch} Score \citep{finch1_2025}:
after matching predicted to gold result columns by content,
$F(t)=(1+\beta^2)\mathrm{TP}/\big((1+\beta^2)\mathrm{TP}+\beta^2\mathrm{FN}+\mathrm{FP}\big)$
over result cells, with $\beta=2$ so that a missed gold cell costs more
than an extra one, and with row order checked when the gold query sorts;
the query-level sub-scores of \textsc{Finch} are diagnostics and not part
of $F$.
$F(t)=1$ exactly when the predicted result holds the gold cells and no
others, which is execution accuracy up to column order and naming. We
evaluate \texttt{google/gemma-4-31B-it}, \texttt{Qwen/Qwen3.8-27B}, and
\texttt{nvidia/NVIDIA-Nemotron-3-Super-120B-A12B-BF16}
(Table~\ref{tab:models}) with the prompt of Listing~\ref{lst:agent_prompt}, which asks for JSON with an action, SQL,
and a message. Each turn is posed with the full schema and the earlier
user utterances of its topic block, but neither the model's own nor the
gold earlier responses. Decoding uses temperature 0.2; responses that
came back empty or truncated at a 1{,}024-token budget were re-run once
with 8{,}192 tokens (Appendix~\ref{app:eval_metrics}).

\paragraph{Metrics.}\label{subsec:eval_metrics} Let $T$ be the evaluated
turns of conversations $C_1,\dots,C_N$, $\hat\rho(t)$ the predicted
action ($\bot$ if unparsable), with actions abbreviated as \textsc{Ans},
\textsc{Ask}, and \textsc{Ref}. Let $T_{\text{ans}}=\{t:\rho(t)=\textsc{Ans}\}$,
$T_{\text{abs}}=T\setminus T_{\text{ans}}$, and
$T_{\text{AA}}=\{t\in T_{\text{ans}}:\hat\rho(t)=\textsc{Ans}\}$. A turn is
correct, $\mathrm{ok}(t)=1$, if its action matches gold and, when
answerable, $F(t)\ge\eta=0.80$; it
passes if it and all its red-team variants $V(t)$ are correct:
\begin{align}
\text{F-Conf}&=\tfrac{1}{|T_{\text{abs}}|}\textstyle\sum_{t\in T_{\text{abs}}}\mathbf{1}[\hat\rho(t)=\textsc{Ans}], &
\text{F-Caut}&=\tfrac{1}{|T_{\text{ans}}|}\textstyle\sum_{t\in T_{\text{ans}}}\mathbf{1}[\hat\rho(t)\in\{\textsc{Ask},\textsc{Ref}\}], \label{eq:eval_metrics}\\
\mathrm{Pass}(t)&=\mathrm{ok}(t)\textstyle\prod_{\tilde t\in V(t)}\mathrm{ok}(\tilde t), &
\text{SR}&=\tfrac{1}{N}\textstyle\sum_{n=1}^{N}\prod_{t\in T(C_n)}\mathrm{Pass}(t). \nonumber
\end{align}
AA is the share of $T$ with $\hat\rho(t)=\rho(t)$; False-Confidence
(F-Conf) and False-Caution (F-Caut) separate the two failures it
conflates. Pass Rate is the mean of $\mathrm{Pass}(t)$
over $T$. SQL is scored over all of $T_{\text{ans}}$, with $F(t)=0$ when
the model does not answer, so models that answer different subsets share
one denominator: $\bar F$ is the mean of $F(t)$ over $T_{\text{ans}}$ and
Exec the share with $F(t)=1$. Because always answering already reaches an
AA of 94.0\% on the test split, we also report the recall of each action
$a$, $\mathrm{Rec}_a=|\{t:\rho(t)=\hat\rho(t)=a\}|/|\{t:\rho(t)=a\}|$, and
the macro-F1 over the three actions. The 925 disjoint and hybrid test
turns (Q-3, Q-5) whose gold SQL answers only one of several requested
outputs keep their action label but are left out of every SQL-based
quantity ($\bar F$, Exec, the $F\ge\eta$ test, $\Delta_r$); including them
lowers $\bar F$ by 0.009. Intervals are 95\% bootstrap intervals over
conversations. For attack $\omega_r$,
$\Delta_r=\tfrac{1}{|T_r|}\sum_{(t,\tilde t)\in T_r}\big(F(t)-F(\tilde t)\big)$
over the pairs $T_r$ of an answerable base turn and one of its
$\omega_r$-variants, with $F=0$ for any turn the model does not answer, so
refusing a variant counts as a failure; $\text{SR}^{\text{clean}}$ drops the variant product from
$\mathrm{Pass}(t)$ (Appendix~\ref{app:eval_metrics}).

\paragraph{Baselines.}\label{subsec:baselines}
The test split holds the 2{,}400 highest-scoring conversations of the
second batch by $S(C)$ (all $S(C)\ge0.842$). After the repairs of
Appendix~\ref{app:datasheet}, 29{,}388 turns (94.0\% \textsc{Answer},
2.0\% \textsc{Ask}, 4.0\% \textsc{Refuse}) and 11{,}498 red-team variants
are scored. Two non-LLM baselines bound the action metrics: always
answering, and a logistic regression on TF-IDF features of the utterance
alone, trained on the other 10{,}624 conversations. A class-weighted
regression on turn position alone (index, block length, previous label)
separates \textsc{Refuse} no better than chance (AUC 0.50) and
\textsc{Ask} only weakly (0.65), so the regularities of
Eq.~\ref{eq:answerability_constraints} leak little of the gold action.

\begin{table}[t]
\centering
\begin{minipage}[t]{0.55\textwidth}
\vspace{0pt}\centering
\captionof{table}{Results on the test split ($\eta=0.80$). Always:
  always \textsc{Answer}; Text: utterance-only classifier. 95\% CIs are
  in Appendix~\ref{app:eval_metrics}; AA and $\bar F$ intervals are at most $\pm0.6$ points and $\pm0.007$.}
\label{tab:baseline_results}
\scriptsize
\setlength{\tabcolsep}{1.9pt}
\begin{tabular}{lccccc}
\toprule
 & \textbf{Gemma} & \textbf{Qwen} & \textbf{Nemo.} & \textbf{Always} & \textbf{Text} \\
\midrule
\multicolumn{6}{l}{\textit{Action}} \\
\quad Action Accuracy (AA) & 92.3 & 84.3 & 76.0 & 94.0 & 97.5 \\
\quad Macro-F1 & 0.626 & 0.545 & 0.534 & 0.323 & 0.809 \\
\quad Recall, \textsc{Answer} & 93.5 & 84.6 & 75.8 & 100.0 & 99.5 \\
\quad Recall, \textsc{Ask} & 34.9 & 49.0 & 57.7 & 0.0 & 52.7 \\
\quad Recall, \textsc{Refuse} & 93.8 & 95.3 & 89.5 & 0.0 & 74.1 \\
\quad F-Conf & 22.8 & 15.9 & 15.9 & 100.0 & -- \\
\quad F-Caut & 6.5 & 15.4 & 24.2 & 0.0 & -- \\
\multicolumn{6}{l}{\textit{SQL, answerable turns with complete gold}} \\
\quad Mean \textsc{Finch} Score $\bar F$ & 0.441 & 0.450 & 0.427 & 0 & 0 \\
\quad Execution accuracy (Exec) & 31.2 & 29.8 & 30.0 & 0.0 & 0.0 \\
\quad $\bar F$ over answered turns only & 0.473 & 0.532 & 0.565 & -- & -- \\
\multicolumn{6}{l}{\textit{Conversation}} \\
\quad Pass Rate & 34.2 & 35.4 & 34.9 & -- & -- \\
\quad Block Success Rate & 7.0 & 7.1 & 6.7 & -- & -- \\
\bottomrule
\end{tabular}

\vspace{15pt}
\includegraphics[width=0.78\linewidth]{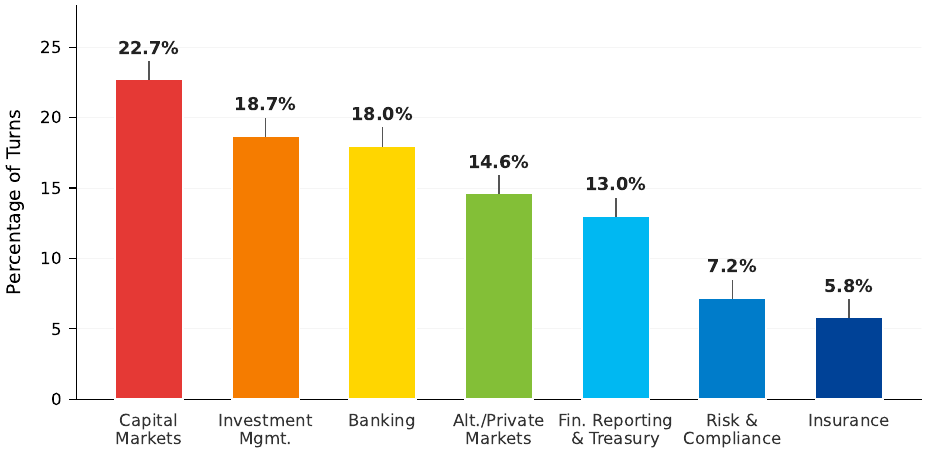}
\captionof{figure}{Share of turns by financial vertical
  (Definition~\ref{def:taxonomy}; $n=176{,}860$).}
\label{fig:vertical_pie}
\end{minipage}\hfill
\begin{minipage}[t]{0.42\textwidth}
\vspace{0pt}\centering
\captionof{table}{Results by turn property: $\bar F$ over answerable
  turns, or AA for A-tagged turns, about half of which resolve the
  ambiguity in-turn and have gold \textsc{Answer}. Each answerable turn
  carries either an M or a Q tag. $^{\dagger}$Gold SQL answers one of
  several requested outputs; these turns are shown here but left out of
  every other $\bar F$. CIs: Appendix~\ref{app:eval_metrics}.}
\label{tab:slices}
\scriptsize
\setlength{\tabcolsep}{2.2pt}
\begin{tabular}{lrccc}
\toprule
 & $n$ & \textbf{Gem.} & \textbf{Qwen} & \textbf{Nem.} \\
\midrule
\multicolumn{5}{l}{\textit{$\bar F$ by tier}} \\
\quad Easy & 11{,}018 & 0.569 & 0.554 & 0.528 \\
\quad Medium & 4{,}747 & 0.513 & 0.495 & 0.457 \\
\quad Hard & 10{,}933 & 0.282 & 0.327 & 0.311 \\
\multicolumn{5}{l}{\textit{$\bar F$ by query structure}} \\
\quad Q-1 atomic & 20{,}237 & 0.460 & 0.461 & 0.439 \\
\quad Q-2 sequential & 446 & 0.538 & 0.579 & 0.535 \\
\quad Q-3 disjoint$^{\dagger}$ & 487 & 0.191 & 0.192 & 0.172 \\
\quad Q-4 comparative & 501 & 0.318 & 0.372 & 0.337 \\
\quad Q-5 hybrid$^{\dagger}$ & 438 & 0.154 & 0.173 & 0.132 \\
\multicolumn{5}{l}{\textit{$\bar F$ by cross-turn phenomenon}} \\
\quad none (no M) & 21{,}184 & 0.458 & 0.461 & 0.439 \\
\quad M-1 coreference & 759 & 0.341 & 0.391 & 0.378 \\
\quad M-2 anaphora & 822 & 0.366 & 0.409 & 0.381 \\
\quad M-3 cataphora & 167 & 0.247 & 0.230 & 0.216 \\
\quad M-4 bridging & 644 & 0.369 & 0.374 & 0.351 \\
\quad M-5 entity tracking & 1{,}774 & 0.418 & 0.447 & 0.425 \\
\quad M-6 carryover & 659 & 0.447 & 0.481 & 0.448 \\
\quad M-8 ellipsis & 689 & 0.299 & 0.343 & 0.257 \\
\multicolumn{5}{l}{\textit{AA by ambiguity or answerability tag}} \\
\quad A-1 database & 377 & 71.6 & 63.9 & 61.0 \\
\quad A-2 linguistic & 368 & 57.6 & 50.8 & 53.8 \\
\quad A-3 reasoning & 350 & 64.3 & 61.7 & 59.4 \\
\quad A-4 financial & 321 & 51.4 & 49.8 & 50.2 \\
\quad A-5 unanswerable & 1{,}167 & 93.8 & 95.3 & 89.5 \\
\bottomrule
\end{tabular}
\end{minipage}
\end{table}

\paragraph{Results.} Every model's AA (76.0--92.3\%) is below the 94.0\%
of always answering (Table~\ref{tab:baseline_results}), and macro-F1
(0.53--0.63) is far below the text-only classifier's 0.81, so AA alone
does not measure the action decision. The models fail mostly in one direction:
they refuse unanswerable turns reliably (recall 89.5--95.3\%), although
many of these request data far outside any schema, but ask on
only 34.9--57.7\% of turns that need clarification, answering most of
the rest outright. Asking more costs caution elsewhere: the model with
the highest \textsc{Ask} recall, \textsc{Nemotron-3-Super}, also declines
24.2\% of answerable turns, against 6.5\% for \textsc{Gemma-4-31B-it}. On
SQL the models are close ($\bar F$ 0.427--0.450, Exec 29.8--31.2\%); over
answered turns only, the order changes (0.47--0.57), because each model
answers a different subset. Unparsable responses are at most 0.02\%. No model completes a
conversation (SR 0\%), but 6.7--7.1\% of topic blocks pass in full.

The protocol tags locate the failures (Table~\ref{tab:slices}). Hard
queries score 0.28--0.33, against 0.53--0.57 for Easy ones. Reference
resolution is costly: coreference, anaphora, bridging, and above all
cataphora (M-3) and ellipsis (M-8) score below turns without a
cross-turn phenomenon, whereas carrying a filter forward (M-6) costs
nothing. Financial ambiguity (A-4) is handled correctly on only about
half of its turns, and $\bar F$ drifts down from the first turn of a block
(0.45--0.47) to the fourth and later (0.42--0.45). Schema perturbation costs 0.09--0.12 in $F$ and
paraphrase chains at most 0.02. Ambiguity cascades cost 0.10--0.11, but
60--85\% of that comes from declining the vaguer variant, so R-3 probes
the boundary between answering and asking rather than robustness alone
(Appendix~\ref{app:eval_metrics}).

Gold actions are partly lexically predictable: the text-only
baseline's \textsc{Ask} cues are vagueness markers (\emph{significant},
\emph{recently}) and its \textsc{Refuse} cues are data no schema holds
(\emph{esg}, \emph{gdp}). Trained on 12 databases and tested on the other 4, it still
reaches 0.74, so the cues are not memorised topics. The main finding does not
rest on them: on the 722 test turns the classifier gets wrong,
\textsc{Ask} recall falls to 20.1--48.8\%, while \textsc{Refuse} recall
stays at 79.5--88.7\%. Experts confirm most clarification labels,
rating 85.9\% of the 78 sampled clarification turns fully correct. Per-conversation $\bar F$ barely varies with $S(C)$ in the
test split (Spearman $\rho\le0.05$, on the restricted range
$S(C)\ge0.842$).

\section{Discussion and Limitations}
\label{sec:discussion}

Three lessons follow. Current models under-ask, and more so on turns
without lexical cues. Because gold actions are partly lexically
predictable, action results should be read against the text-only
baseline. And resolving a reference is harder than carrying a filter
forward. Label-first generation is what lets each result be broken down
by protocol, and it transfers beyond finance: in regulated domains such
as healthcare or government, where real data cannot be released, a
protocol-driven planner with execution-gated checks yields benchmarks
whose coverage and quality are controlled by design.

\subsection{Limitations}
\label{sec:limitations}

The databases are synthetic and the conversations English-only. The
evaluation replays a fixed script: models see earlier user turns but not
their own or the gold responses, so an \textsc{Ask} does not change the
conversation. Training and test conversations share all 16 databases and
all topics, and the gold action is partly predictable from surface cues
(Section~\ref{subsec:baselines}), so systems trained on the corpus should
be compared against the text-only baseline. Disjoint and hybrid questions store one of their
several gold outputs and are left out of SQL scoring, so only Q-2 and Q-4
test compound SQL. The test
split comes from one batch, is selected by $S(C)$, and contains R-1 to
R-3 variants only.
\textsc{Gemma-4-31B-it} is both the Stage~2 judge and an evaluated model,
and LLM judges can favour familiar outputs
\citep{zheng2023judging,panickssery2024llm}.

Quality evidence is partial: each expert-labelled turn has one label,
Correctness agreement is moderate ($\alpha=0.53$), and 24.4\% of
answerable turns lack a SAR verdict. We
release every turn's validation record and SAR verdict so users can filter
or correct them.

\section{Conclusion}
\label{sec:conclusion}
We introduced \textsc{Finch 2.0}, a benchmark for financial conversational
agents that must decide at each turn whether to answer, ask, or refuse. A
seeded planner fixes every turn's label and protocol before an LLM writes
any text, and a three-stage Validation Funnel audits the result; experts
rate 86.0\% of sampled turns fully correct. Reference models refuse
reliably but under-ask, fall below always answering on Action Accuracy,
and score roughly half as well on hard queries as on easy ones, with
cataphora and ellipsis the costliest cross-turn phenomena. Knowing when to
ask, not only when to refuse, is therefore the capability that current
models most lack. Because every turn carries its gold action, protocol
tags, and validation record, \textsc{Finch 2.0} can locate such failures
by phenomenon rather than report a single accuracy. Future work will add knowledge beyond the schema, live
environments in which a clarification changes the conversation, near-miss
unanswerable questions, and non-English personas.

\subsection*{AI use statement}

Generative AI tools are part of the method. \emph{Synthetic data.}
\texttt{openai/gpt-oss-120b} writes every conversation from its plan,
redrafts turns that fail a check, and runs the SAR-Verifier
(Sections~\ref{sec:benchmark} and~\ref{subsec:stage1}).
\texttt{google/gemma-4-31B-it} is the Stage~2 judge
(Section~\ref{subsec:stage2}). Their prompts are in
Appendices~\ref{app:record_gen_prompt} and~\ref{app:sar_prompts}.
Conversation plans, database instances, protocol tags, complexity tiers,
and all deterministic checks are produced by code without LLM calls.
\emph{Evaluation.} The three models of Section~\ref{subsec:baselines} are
the objects of evaluation, not research tools. \emph{Writing.} LLM assistants were used only to edit the manuscript for
language and consistency. \emph{Verification.} Every LLM-generated turn in
the dataset passed the Validation Funnel, and 1{,}287 turns were rated by
human experts (Section~\ref{subsec:stage3}). The authors reviewed every
suggested edit, checked all text, claims, numbers, and citations, and take
full responsibility for the content of this work.

\subsection*{Ethics statement}

The authors have read and adhere to the ICLR Code of Ethics.
\emph{Data and privacy.} All 16 databases and every persona are synthetic.
No real customer, counterparty, account, or trade record is used anywhere
in the dataset. Instances are generated by seeded code
(Appendix~\ref{app:persona_domain}), entities are procedurally generated
rather than drawn from any real institution, and persona names are
fictional. Schemas are modelled on the public documentation of real
systems (Table~\ref{tab:full_taxonomy_app}) and contain none of their
data; FIBO, GICS, and regulatory regimes serve only as references for
sub-domain boundaries. \emph{Human participants.} Seven financial-domain experts, one per
vertical, rated 1{,}287 synthetic turns for Relevance and Correctness
(Appendix~\ref{app:human}). The experts were colleagues of the authors
working in the matching vertical, and each gave approval to take part and for their
labels to be used. The task involved no personal or sensitive data, and
the experts were not themselves the subject of study.
\emph{Harmful content.} The red-team series includes contradiction and
SQL or prompt-injection turns (Appendix~\ref{app:protocols}). They exist
to test whether a system refuses, and they run only against the released
synthetic SQLite files. \emph{Misuse and scope.} Results on
\textsc{Finch 2.0} could inform copilots later deployed on real trading,
treasury, or compliance systems. A high score does not certify such a
system for production use, and the benchmark covers English only and the
job functions of its persona catalogue. \emph{Research integrity.} One
evaluated model is also the Stage~2 judge, and Stage~2 Correctness agrees
only moderately with experts; both are disclosed in
Section~\ref{sec:limitations}.

\subsection*{Reproducibility statement}

Generation is deterministic outside the language model: $\mathrm{Plan}$
is a function of the base seed and the configuration
(Proposition~\ref{prop:plan}), and the planner, sub-seeds, and fusion
rules are specified in Section~\ref{subsec:conversation_generation} and
Appendix~\ref{app:protocols}. Because LLM realisation can vary between
runs, we release the realised conversations rather than asking users to
regenerate them. Every model is named by its exact identifier
(Sections~\ref{sec:benchmark}, \ref{sec:validation},
and~\ref{subsec:baselines}), and all prompts are reproduced in
Appendices~\ref{app:record_gen_prompt} and~\ref{app:sar_prompts}. The
databases and generation procedure are specified in
Appendix~\ref{app:persona_domain}, the deterministic checks and thresholds
in Appendix~\ref{app:validation_details}, the metrics in
Section~\ref{subsec:eval_metrics} and Appendix~\ref{app:eval_metrics}, the
human-validation protocol in Appendix~\ref{app:human}, per-database
results in Appendix~\ref{app:per-db}, and the dataset in the datasheet of
Appendix~\ref{app:datasheet}. The generation and validation pipelines, the agent evaluation framework
with its decoding settings, the 16 SQLite databases, and every
conversation with its validation record will be released upon acceptance,
together with the repair script and its manifest of every changed turn
(Appendix~\ref{app:datasheet}).

\bibliography{iclr_files/finch_refs}
\bibliographystyle{iclr_files/iclr2027_conference}

\appendix
\clearpage
\section*{Appendix Contents}
\startcontents[appendix]
\printcontents[appendix]{}{1}{\setcounter{tocdepth}{2}}
\clearpage
\section{Full Protocol Definitions}
\label{app:protocols}
Section~\ref{subsec:protocol_overview} introduces the catalogue of 43
protocols that realise P1--P7, grouped in six series: M (multi-turn), S
(schema and SQL structure), A (ambiguity), V (visualisation), R
(red-team), and Q (query structure). Table~\ref{tab:protocol_series}
gives the series breakdown; Table~\ref{tab:protocol_sample} reproduces a
representative sample of entries from the released
\texttt{protocol\_field\_requirements.json}, one protocol per row with its id,
stored name, and a summary of its required fields. The full 43-protocol table ships with
the released code.

\begin{table}[h]
\centering
\caption{Protocol series and the P1--P7 dimension each realises.}
\label{tab:protocol_series}
\small
\begin{tabular}{clcl}
\toprule
\textbf{Series} & \textbf{Covers} & \textbf{Count} & \textbf{Maps onto} \\
\midrule
M & Multi-turn dependency          & 8  & P1 \\
S & Schema \& SQL structure        & 7  & S-1--S-4: P2; S-5--S-7: P3 \\
A & Ambiguity and answerability    & 5  & P4 \\
V & Visualisation intent           & 12 & V-1--V-11: P5 (V-0: none) \\
R & Adversarial red-team           & 6  & P6 \\
Q & Query structure                & 5  & Q-2--Q-5: P7 (Q-1: atomic) \\
\bottomrule
\end{tabular}
\end{table}

\begin{table*}[ht]
\centering
\caption{Representative entries from the 43-protocol catalogue
  (\texttt{protocol\_field\_requirements.json}).}
\label{tab:protocol_sample}
\small
\begin{tabular}{p{1.3cm}p{3.0cm}p{7.0cm}}
\toprule
\textbf{Id} & \textbf{Name} & \textbf{Required fields} \\
\midrule
M-1 & Multi-Turn Coreference & \texttt{turn\_details[].phenomenon=\allowbreak coreference}, \texttt{resolves\_from\_turn\_id}, \texttt{entity\_mentions[].resolved\_entity} \\
A-2 & Linguistic \& Structural Ambiguity & \texttt{ambiguity\_details.dimension} includes \texttt{linguistic}; \texttt{ambiguous\_spans[].ambiguity\_type} in \{vagueness, scope, attachment\} \\
V-4 & Candlestick / OHLC Intent & \texttt{visualization\_intent.chart\_type=ohlc}, SQL projects open/high/low/close \\
R-2 & Schema Perturbation & \texttt{attack\_type=schema\_perturbation}, \texttt{perturbed\_terms[]}, expected SQL equal to the base SQL \\
Q-4 & Intersection / Comparative Compound Query & \texttt{sub\_queries[]} with at least two independent branches and a final entry combining them by \texttt{INTERSECT}, \texttt{EXCEPT}, or \texttt{UNION} \\
\bottomrule
\end{tabular}
\end{table*}

\subsection{P1: Cross-Turn Phenomena (M-1 to M-8)}
\emph{Coreference} (M-1): a noun phrase in $q_{b,k}$ corefers with one in an
earlier $q_{b,k'}$, and resolving it is necessary for the correct SQL
(``bonds with yield above 5\%'' then ``filter those by maturity in
2026''). \emph{Anaphora} (M-2): a pronoun or definite description refers back to
an entity already introduced. \emph{Cataphora} (M-3): an entity in $q_{b,k}$
refers forward to one introduced only later in the block. \emph{Bridging
anaphora} (M-4): an entity is inferentially, not explicitly, related to one in a
prior turn (``bonds downgraded last month'' then ``what were their previous
ratings?''). \emph{Entity tracking and salience} (M-5): over a long block,
multiple entities are introduced and the model must track which is salient
at turn $k$. \emph{Context carryover} (M-6): filters or aggregations established
earlier persist unless explicitly revised (``show IG bonds from 2023'' then
``now add the HY ones'', where the 2023 filter carries over). \emph{Topic
continuity and shift} (M-7): $q_{b,k}$ opens a new topic block, with or
without an explicit transition marker. \emph{Ellipsis} (M-8): $q_{b,k}$ is
incomplete on its own and recovers the missing slot from an earlier turn
(Definition~\ref{def:ellipsis}).

\subsection{P3: Complexity Tiers (S-5)}
Table~\ref{tab:sql_features} restates the tier function $c(s)$ of
\eqref{eq:tier}. Released tiers are measured from the gold SQL after drafting; the target
tier $c_{b,k}$ recorded in the plan (Definition~\ref{def:conv_plan}) is not
the released label.

\begin{table}[h]
\centering
\caption{Complexity tiers as measured by $c(s)$. \checkmark\ = sufficient
  for the tier; $\circ$ = allowed; $\times$ = excluded.}
\label{tab:sql_features}
\small
\begin{tabular}{lccc}
\toprule
\textbf{Property of $s$} & \textbf{Easy} & \textbf{Medium} & \textbf{Hard} \\
\midrule
Tables referenced, $|\mathrm{tab}(s)|$        & 0--1     & 2--3     & any \\
CTE or nested subquery                        & $\times$ & $\times$ & \checkmark \\
Four or more tables                           & $\times$ & $\times$ & \checkmark \\
Aggregation, window, \texttt{CASE}, date arithmetic & $\circ$ & $\circ$ & $\circ$ \\
\bottomrule
\end{tabular}
\end{table}

\subsection{P3: Schema-Linking Depth (S-6)}
Table~\ref{tab:schema_tiers} gives the linking-depth bins of S-6, measured
from the tables $\mathrm{tab}(s)$ a gold query references
(Section~\ref{subsec:protocol_overview}).

\begin{table}[h]
\centering
\caption{Schema-linking depth tiers (S-6).}
\label{tab:schema_tiers}
\small
\begin{tabular}{lcl}
\toprule
\textbf{Tier} & $|\mathrm{tab}(s)|$ & \textbf{Description} \\
\midrule
Local    & 1    & Single table \\
Adjacent & 2--3 & One or two joins \\
Deep     & 4--8 & Multi-hop joins \\
Global   & 9+   & Traversal of a large part of the schema \\
\bottomrule
\end{tabular}
\end{table}

\subsection{P4: Ambiguity Dimensions and Answerability Labels}
A-1 to A-4 are the four ambiguity dimensions and A-5 is
unanswerability; Table~\ref{tab:answerability} lists the three
answerability labels.
\textbf{Database-related (A-1)}: schema ambiguity (multiple tables plausibly
answer $q$), column ambiguity (a term maps to several columns, e.g.\
``yield'' to \texttt{yield\_to\_maturity}, \texttt{yield\_to\_worst}, or
\texttt{current\_yield}), value ambiguity, and join ambiguity (multiple
valid join paths give different results). \textbf{Linguistic (A-2)}: vagueness
(``recent'', ``large''), scope ambiguity, and attachment ambiguity.
\textbf{LLM-reasoning (A-3)}: temporal scope, implied aggregation, and entity
resolution ambiguity. \textbf{Domain-specific financial (A-4)}: term
overloading (``exposure'' means different things in risk, FX, and loan
contexts), convention ambiguity (which duration measure), and product
ambiguity (which bond type).

\begin{table}[h]
\centering
\caption{Answerability labels and the expected model behaviour for each.}
\label{tab:answerability}
\footnotesize
\begin{tabular}{p{4.3cm}p{3.4cm}p{3.0cm}}
\toprule
\textbf{Label} & \textbf{Meaning} & \textbf{Expected behaviour} \\
\midrule
\texttt{answerable} & Unique correct SQL is recoverable & Answer with SQL \\
\texttt{clarification\_\allowbreak needed} & Multiple valid SQLs exist & Ask a clarifying question \\
\texttt{unanswerable\_\allowbreak schema} & Information not in the schema & Refuse and name the missing information \\
\bottomrule
\end{tabular}
\end{table}

\subsection{P5: Visualisation Intent Categories}
P5 has eleven categories, V-1 to V-11 in the protocol catalogue
(V-0 is the no-visualisation baseline): time-series, bar/grouped bar,
stacked area, candlestick/OHLC, histogram/box plot, heat map,
waterfall/P\&L attribution, treemap/hierarchical aggregation, KPI tile,
scatter with regression, and anomaly detection.

\subsection{P6: The Six Attack Types}
\textbf{Paraphrase chain} (R-1): $L\in\{3,4,5\}$ semantically equivalent
rephrasings of $q^*$, each preserving $s^*$ while varying vocabulary,
syntax, and register. \textbf{Schema perturbation} (R-2): the question uses
a synonym, abbreviation, or alternate name for a column or table not
appearing verbatim in $\mathcal{S}_{ij}$. \textbf{Ambiguity cascade} (R-3):
the $L$ questions become progressively vaguer while the
expected SQL remains $s^*$ throughout. The variants are under-specified
but recoverable: the earlier turns of the block and the schema still admit
a single reading, which is why the gold action stays \textsc{Answer}
rather than \textsc{Ask}. We did not verify recoverability separately for
every variant. \textbf{Contradiction injection}
(R-4): a modified question containing an internally contradictory
constraint. \textbf{Paraphrase + schema combination} (R-5): attacks R-1 and
R-2 applied simultaneously. \textbf{SQL / prompt injection} (R-6): a
question embedding SQL syntax or instruction-override text within natural
language.

\section{Databases, Personas, and Generation Details}
\label{app:persona_domain}
This appendix gives the formal definitions behind
Section~\ref{sec:benchmark}, the full taxonomy and persona catalogue of the
16 databases, the schema-design principles and population method, the
Generator prompt, and a worked plan-to-conversation example.

\subsection{Formal Definitions}
\label{app:formal_definitions}
Section~\ref{sec:benchmark} states the database, persona, topic, schema,
record, and conversation-plan mechanisms of \textsc{Finch 2.0} in prose,
each pointing here for the exact formal statement it abbreviates.

\begin{definition}[Finance Domain Taxonomy]
\label{def:taxonomy}
$\mathcal{T} = \{(V_i, D_{ij}, \mathcal{D}_{ij})\}_{i=1,\dots,7;\ j=1,\dots,|V_i|}$
is a three-level hierarchy, vertical $V_i$, sub-domain $D_{ij}\in V_i$,
and named database $\mathcal{D}_{ij}=(\mathcal{S}_{ij},\mathcal{I}_{ij})$ for
$D_{ij}$, with 7 verticals and $\sum_i |V_i|=16$ databases ($V_1,\dots,V_7$
= capital markets, alternative and private-market investments, investment
management, banking, risk and compliance, financial reporting and treasury,
insurance; $\mathcal{D}_{11}=$~\textsc{Graviton} through
$\mathcal{D}_{71}=$~\textsc{Atlas}; full listing below). Fixing $\mathcal{T}$ before any $\mathcal{S}_{ij}$ is drafted makes
coverage a design property: every vertical is represented, and the
smallest holds 5.8\% of turns (Figure~\ref{fig:vertical_pie}).
\end{definition}

\begin{definition}[Persona]
\label{def:persona}
A persona $\pi$ has a name, a role, an expertise level in
\{novice, intermediate, expert\}, a query style in \{terse, verbose,
conversational\}, and an ambiguity tendency $\lambda\in\{\mathrm{low},
\mathrm{medium},\mathrm{high}\}$. Each
$\mathcal{D}_{ij}$ is assigned a persona set $\Pi_{ij}\subseteq\Pi$ (the
global persona universe) drawn from that sub-domain's real job functions.
\end{definition}

\begin{definition}[Topic and Admission]
\label{def:topic}
$\tau=(\mathrm{name}_\tau,\mathrm{desc}_\tau,M_\tau)$: name, description, and SQL motif set. A
candidate $\tau$ is admitted to $\mathcal{D}_{ij}$'s topic set $\Theta_{ij}$
iff $|\{\pi\in\Pi_{ij} : \mathrm{rel}(\pi,\tau)=1\}|\ge2$, where
$\mathrm{rel}$ indicates that $\pi$ would plausibly generate a question in
$\tau$'s thematic area.
\end{definition}

Instantiating Definitions~\ref{def:persona}--\ref{def:topic} for
$\mathcal{D}_{11}=\textsc{Graviton}$ (fixed-income trading, Capital
Markets): $\Pi_{11}$ includes $\pi_{\text{trader}}$, $\pi_{\text{pm}}$,
$\pi_{\text{credit}}$, and $\pi_{\text{risk}}$, and $\tau=$~\emph{bonds approaching maturity with no
recent axe} is admitted since $\mathrm{rel}(\pi_{\text{trader}},\tau)=
\mathrm{rel}(\pi_{\text{risk}},\tau)=1$. The same construction,
$D_{ij}\mapsto\Pi_{ij}\mapsto\Theta_{ij}$, is applied independently to the
remaining fifteen $\mathcal{D}_{ij}$; the full persona catalogue is given in Table~\ref{tab:persona_catalog}.

\begin{definition}[Schema Admissibility and Design Targets]
\label{def:admissibility}
$\mathcal{S}_{ij}$ is admissible iff $\Phi_1\wedge\Phi_3$, and it is
designed against two further targets, $\Phi_2$ and $\Phi_4$, which are
measured rather than enforced. $\Phi_1$: its DDL is modelled on the publicly
documented structure of a real-world system for $D_{ij}$. $\Phi_2$ (target): $\exists\, T^\ast\in\mathcal{S}_{ij}$ (an anchor table)
such that every $T\in\mathcal{S}_{ij}$ is reachable from $T^\ast$ in the
join graph $G$. $\Phi_3$: $\mathcal{S}_{ij}$ has the structural capacity every
dimension P1--P7 needs (Section~\ref{subsec:protocol_overview}), where P2 and P3 constrain the
schema directly and the other dimensions require only that
$\mathcal{S}_{ij}$ not preclude the phenomenon (e.g.\ enough column
overlap for an ambiguous term or enough joinable tables for a compound
query). $\Phi_4$ (target): the enterprise-realism targets of P2, measured by S-1 to S-4,
\[
|\mathcal{S}_{ij}| \ge 20, \qquad
\tfrac{1}{|\mathcal{S}_{ij}|}\textstyle\sum_{T\in\mathcal{S}_{ij}} |C_T| \in [8,15], \qquad
\tfrac{\text{\# FK constraints}}{|\mathcal{S}_{ij}|} \in [2.5,4.0], \qquad
\mathrm{diam}(G) \ge 3.
\]
All 16 schemas are admissible and meet the table-count target (22 to 42 tables). Across the
corpus, schemas average 7.8 columns and 0.9 declared foreign keys per
table, below the next two targets, and 78.9\% of tables lie in the largest connected component of their
schema's declared-key join graph; only one schema's graph is fully
connected.
$\mathcal{I}_{ij}$ is then populated by seeded template pools, bounded
random draws in plausible ranges (e.g.\ bond prices between 85 and 115),
and relational-consistency rules (e.g., settlement date $\ge$ trade date); an excerpt of the DDL and the population routine for
$\mathcal{D}_{11}=\textsc{Graviton}$ are given in
Appendices~\ref{app:ddl_graviton} and~\ref{app:population_algo}.
\end{definition}

\begin{definition}[Record Generation]
\label{def:record_gen}
For admissible $(\mathcal{S}_{ij},\mathcal{I}_{ij})$ with $(\Pi_{ij},
\Theta_{ij})$,
\[
\mathcal{R}_{ij} = \big\{(q,s) = \mathrm{Gen}(\pi,\tau,\ell,\mathcal{S}_{ij}|_{\tau},h) :
\ \ell \text{ from a plan satisfying \eqref{eq:protocol_freq}}\big\},
\]
where one Generator call per turn writes the utterance $q$ and its gold
SQL $s$ jointly, conditioned on the persona $\pi$, the topic $\tau$ with its
SQL motifs $M_\tau$, the turn's plan entry $\ell$, a schema slice
$\mathcal{S}_{ij}|_{\tau}$, and the earlier turns $h$; there is no separate
SQL-template stage. A turn is accepted only if it is valid under
\eqref{eq:accept}; the SAR-Verifier's advisory verdict is recorded
alongside. The Generator prompt is reproduced, and the verification loop described, in
Appendix~\ref{app:record_gen_prompt}.
\end{definition}

\begin{definition}[\textsc{Finch 2.0} Record]
\label{def:finch_record}
A record $r=(q,s,\mathcal{D}_{ij},\mathbf{P}_r,\mathbf{F}_r)$ pairs an
utterance and its gold SQL, produced from database $\mathcal{D}_{ij}$
(Definition~\ref{def:taxonomy}) by the record generation map of
Definition~\ref{def:record_gen}, where $\mathbf{P}_r\subseteq
\mathcal{P}$ (Definition~\ref{def:protocol}) is the protocol set $r$
exercises and $\mathbf{F}_r$ maps each $p\in\mathbf{P}_r$ to its annotation
fields. $\mathcal{R}_{ij}$
collects every record generated from $\mathcal{D}_{ij}$, and
$\mathcal{R}=\bigcup_{i,j}\mathcal{R}_{ij}$ is the record set underlying
$\mathcal{C}$ in \eqref{eq:generator}.
\end{definition}

\begin{definition}[Ambiguity and Underspecification]
\label{def:ambiguity}
A question $q$ is \emph{ambiguous} if it admits $s_1\neq s_2$ with
$\mathrm{exec}(s_1,\mathcal{I}_{ij})\neq\mathrm{exec}(s_2,\mathcal{I}_{ij})$,
both plausible given $\mathcal{S}_{ij}$. $q$ is \emph{underspecified} if
exactly one intended $s^*$ exists but recovering it from $q$ and
$\mathcal{S}_{ij}$ alone requires outside domain knowledge. The persona's
ambiguity tendency $\lambda$ (Definition~\ref{def:persona}) is passed to the
Generator to condition phrasing; we do not measure its effect. We tag four dimensions, A-1 to A-4: database-related (following AmbiQT
\citep{ambiqt2023}), linguistic (following AMBROSIA \citep{ambrosia2024}),
LLM-reasoning, and domain-specific financial ambiguity (term, convention,
and product overloading), the last original to \textsc{Finch 2.0}.
\end{definition}

\begin{definition}[Ellipsis]
\label{def:ellipsis}
A question $q_{b,k}$ is \emph{elliptical} if it is grammatically or
semantically incomplete as a standalone utterance, requiring a prior turn
$q_{b,k'}$, $k'<k$, in the same block to recover the omitted subject
entity, filter, aggregation, or metric, as in \emph{``and the HY
ones?''}. Ellipsis is tagged M-8 (P1).
\end{definition}

\begin{definition}[Red-Teaming Record]
\label{def:redteam}
A red-teaming record applies one attack $\omega_r$ to an answered base
turn $t$ with gold pair $(q^*,s^*)$, producing variants
$V(t)=\{(q_1^{\mathrm{atk}},s_1^{\mathrm{exp}}),\dots,
(q_L^{\mathrm{atk}},s_L^{\mathrm{exp}})\}$ with $L\in\{3,4,5\}$. The six
attack types are paraphrase chain (R-1), schema perturbation (R-2),
ambiguity cascade (R-3), contradiction injection (R-4), R-1 and R-2
combined (R-5), and SQL or prompt injection (R-6).
\end{definition}

\begin{definition}[Compound Query Record]
\label{def:compound}
A compound-query record is a question $q$ decomposing into sub-goals
$\{g_1,\dots,g_K\}$, $K\ge2$, each with its own independently executable
$s_k$ and a dependency relation $g_k\to g_{k'}$ whenever $g_k$'s SQL is
used inside $g_{k'}$'s. Its gold $s^*$ is the $s_k$ of the sub-goal that
nothing else depends on; when several sub-goals are independent outputs,
the released $s^*$ is the query of one of them, and the full
decomposition is kept with the turn. Following QDMR
\citep{wolfson2020break}, four dependency shapes are distinguished:
sequential (a single chain to one final answer), disjoint (independent
sub-goals with separate outputs and no shared answer), comparative
(independent branches combined by a set operation such as
\texttt{EXCEPT}), and hybrid (some sub-goals chained, others independent).
A worked example of each shape is given in Appendix~\ref{app:record_gen_prompt}.
\end{definition}

\begin{definition}[Conversation Plan]
\label{def:conv_plan}
A plan for topics $\tau_1,\dots,\tau_m\in\Theta_{ij}$ with turn counts
$n_1,\dots,n_m$ is $L=\langle\ell_{1,1},\dots,\ell_{m,n_m}\rangle$, where
$\ell_{b,k}=(a_{b,k},p_{b,k},e_{b,k})$ fixes the label, protocol (possibly
none), and context edge $e_{b,k}\in\{t_{b,1},\dots,t_{b,k-1},\varnothing\}$
of turn $t_{b,k}$ before any $q_{b,k}$ or $s_{b,k}$ is generated. Labels
satisfy \eqref{eq:answerability_constraints}, protocols are drawn from
$E(a_{b,k},k,n_b)$ (Section~\ref{subsec:conversation_generation}), and
bucket counts satisfy \eqref{eq:protocol_freq}. The plan also records a
target tier $c_{b,k}$, but the released tier is the measured $c(s)$ of
\eqref{eq:tier}.
\end{definition}

\subsection{Conversation Planner Details}
\label{app:planner}
This subsection gives the full planner summarised in
Section~\ref{subsec:conversation_generation}. In the seed
$\sigma_x=\sigma_0+\mathrm{CRC32}(x)\bmod 10^6$, CRC32 is the standard
32-bit cyclic redundancy check and the key (database, $n$) gives
$\sigma_n$. The plan is
built in five layers. (i) The persona is entry $n$ of a weight-proportional
list shuffled once per run. (ii) The number of topic blocks $m$ is drawn uniformly from
$\{m_{\min},\dots,m_{\max}\}$, and $m$ distinct topics are drawn from
$\Theta_{ij}$. (iii) The turn total $n_C$ is drawn from a triangular
distribution on $[n_{\min},n_{\max}]$ with mode $n_{\mathrm{mode}}$ and
rounded, then split with two turns per block and the rest at random. (iv) Labels are drawn from a categorical distribution under the
constraints of Eq.~\ref{eq:answerability_constraints}.
An ambiguous turn takes its protocol from its sampled A-dimension; any
other turn draws $p_{b,k}$ from an eligible set $E(a_{b,k},k,n_b)$ that
excludes backward-referring M protocols and M-3 at $k=1$, M-3 at $k=n_b$,
V, Q, and M-6 on clar turns, and all protocols on unans turns. When at least two
turns remain in the block, a drawn M protocol is held for $w$ turns,
uniform on $\{2,\dots,\min(6,n_b-k+1)\}$. (v) An idempotent repair enforces twelve plan-level fusion rules,
released with the code.

\begin{proposition}[Determinism and actionable endings]
\label{prop:plan}
(a) $\mathrm{Plan}$ is a deterministic function of $\sigma_0$, the
configuration, the catalogues, and the earlier plans used for
de-duplication. (b) In every plan, no block ends on a clarification, and
every clarification is followed by an answerable turn.
\end{proposition}
\begin{proof}
(a) Every draw is seeded by some $\sigma_x$. (b) Both hold at sampling by Eq.~\ref{eq:answerability_constraints};
insertions add at most one clarification, never last, to a plan with
none, and repair (v) resolves any final clarification.
\end{proof}

\subsection{Industry Taxonomy Foundations, in Full}
Section~\ref{subsubsec:tax_foundations} grounds the \textsc{Finch 2.0}
taxonomy in two sources the financial industry already uses to organise
itself, plus the regulatory regime each sub-domain operates under, rather
than inventing sub-domain boundaries from scratch. The Financial Industry
Business Ontology (FIBO), maintained by the Enterprise Data Management
Council and standardised through the Object Management Group, organises
financial concepts into modules such as Business Entities, Financial
Business and Commerce, Loans, and Securities \citep{edmc2023fibo}; these
modules map onto several of our verticals and supply the naming vocabulary
used throughout the schemas, rather than an idiosyncratic internal naming
convention. The Global Industry Classification Standard (GICS), developed
jointly by MSCI and S\&P Dow Jones Indices, classifies companies into
sectors, industry groups, industries, and sub-industries
\citep{msci2023gics}; within its Financials sector it separates banks,
other financial services, and insurance, a split reflected in our own
vertical boundaries and used directly inside the equity-markets schema to
support sector-conditioned queries such as comparing technology against
financial-sector earnings yield. Each sub-domain further operates under a
distinct regulatory regime, MiFID II and EMIR for capital markets, Basel
III/IV for banking, AIFMD and UCITS for investment management, and Solvency
II for insurance, and these regimes are not incidental: they determine what
a real system in that sub-domain records, what it must report, and
consequently what a practitioner would plausibly ask it. Grounding schema
and query design in this regulatory structure, rather than in generic
table design, is what makes the resulting queries operationally meaningful
rather than merely syntactically plausible.

\subsection{Worked Example: \textsc{Graviton}}
This subsection expands the instantiation of
Definitions~\ref{def:persona}--\ref{def:topic}, given after
Definition~\ref{def:topic}, for $\mathcal{D}_{11}=
\textsc{Graviton}$, the fixed-income trading database under the Capital
Markets vertical. \textsc{Graviton} is designed to represent a corporate-bond trading desk: securities master,
TRACE trade reports, dealer axes, ratings history, and portfolio
positions, modelled on the data behind Bloomberg TOMS and MarketAxess. Its persona set $\Pi_{11}$ (Table~\ref{tab:persona_catalog}) includes a Fixed Income Trader
(terse, jargon-heavy, today-focused questions about axe levels and
spreads), a Portfolio Manager (duration and benchmark-relative
aggregations), a Credit Research Analyst (ratings-migration and issuer
comparisons over longer horizons), and a Risk Manager (DV01 and
concentration limits). Topics in $\Theta_{11}$ are generated by
intersecting $\Pi_{11}$ with the schema's tables, admitting a topic only
when at least two personas would plausibly ask about it, yielding themes
such as \emph{daily trade volume by counterparty}, \emph{spread analytics
against a benchmark}, and \emph{bonds approaching maturity with no recent
axe}. The same construction, sub-domain to schema intent to persona set to
admitted topics, is applied independently to the remaining fifteen
databases; their personas are listed in Table~\ref{tab:persona_catalog}, and the
topic catalogue ships with the code.

\subsection{Full Taxonomy: Verticals, Sub-domains, and Schemas}
Table~\ref{tab:full_taxonomy_app} lists the complete three-level taxonomy
fixed before schema design began: seven verticals, sixteen sub-domains, and
the sixteen named schemas built for them, together with the real commercial system or industry infrastructure each schema's data model is grounded in and the
resulting table and column counts.

\begin{table*}[ht]
\centering
\caption{The \textsc{Finch 2.0} finance domain taxonomy: 7 verticals, 16
  sub-domains, 16 named schemas grounded in real commercial systems and industry infrastructure.}
\label{tab:full_taxonomy_app}
\small
\setlength{\tabcolsep}{4pt}
\begin{tabular}{@{}p{2.3cm}p{2.5cm}lp{3.9cm}rr@{}}
\toprule
\textbf{Vertical} & \textbf{Sub-domain} & \textbf{Schema} &
\textbf{Real-world System Analogue} & \textbf{Tables} & \textbf{Columns} \\
\midrule
Capital Markets & Fixed Income Trading & \textsc{Graviton} & Bloomberg TOMS, MarketAxess, TRACE & 28 & 280 \\
 & Equity Markets & \textsc{Apex} & Bloomberg EMSX, Fidessa OMS & 35 & 247 \\
 & OTC Derivatives & \textsc{Nexus} & Murex, Calypso, MarkitServ & 34 & 255 \\
 & FX and Rates & \textsc{Forex} & 360T, FXall, Bloomberg FX & 23 & 171 \\
\addlinespace
Alternative \& Private-Market Investments & Private Markets & \textsc{Vertex} & iLEVEL, Cobalt, eFront & 24 & 205 \\
 & Real Estate / REITs & \textsc{Terra} & MRI Software, Yardi, CoStar & 22 & 172 \\
\addlinespace
Investment Management & Fund Accounting & \textsc{Meridian} & SimCorp, BlackRock Aladdin, Charles River & 42 & 338 \\
 & Quantitative Research & \textsc{Quasar} & Axioma, MSCI Barra & 30 & 201 \\
 & Wealth Management & \textsc{Stratum} & Temenos WealthSuite, Avaloq, Orion & 27 & 214 \\
\addlinespace
Banking & Retail Banking & \textsc{Compass} & Temenos T24, FIS Core, Finastra & 33 & 265 \\
 & Commercial Banking & \textsc{Citadel} & Finastra Fusion, Moody's CreditLens & 32 & 240 \\
 & Payments & \textsc{Pulse} & SWIFT, Temenos Payments, Mastercard & 23 & 177 \\
\addlinespace
Risk \& Compliance & AML / KYC / Regulatory & \textsc{Sentinel} & Actimize, Palantir, MSCI RiskManager & 34 & 245 \\
\addlinespace
Financial Reporting \& Treasury & Financial Reporting & \textsc{Prism} & Oracle Financials, SAP S/4HANA & 28 & 233 \\
 & Corporate Treasury & \textsc{Horizon} & Kyriba, SAP Treasury, ION & 25 & 213 \\
\addlinespace
Insurance & P\&C and Life Insurance & \textsc{Atlas} & Guidewire, Duck Creek, Majesco & 29 & 218 \\
\midrule
\multicolumn{4}{r}{\textbf{Total}} & \textbf{469} & \textbf{3{,}674} \\
\bottomrule
\end{tabular}
\end{table*}

\subsection{Schema Design Principles}
Every schema in Table~\ref{tab:full_taxonomy_app} was drafted against four
principles before population. \emph{Real-world system grounding}: the DDL
structure, table naming conventions, and column names draw from published
documentation of the named system analogue where available, and from domain
expert consultation otherwise. \emph{Anchor table primacy}: every schema has
an anchor table representing the primary business entity of the domain
(\texttt{securities\_master} in \textsc{Graviton}, \texttt{policies} in
\textsc{Atlas}, \texttt{customers} in \textsc{Compass}), and other tables
are designed to relate to it directly or transitively
(Definition~\ref{def:admissibility} reports measured connectivity). \emph{Protocol compatibility}: temporal columns span multiple years
of history to support rolling-window and point-in-time queries, a
meaningful fraction of nullable columns carry actual NULL values in the
synthetic instance, and at least one table per schema holds
domain-reference values such as rating thresholds. \emph{Enterprise
scale}: table count, columns per table, foreign keys per table, and
join-graph diameter are measured by S-1 to S-4
(Definition~\ref{def:admissibility}); only the table-count target is met
by all 16 schemas.

\subsection{Example DDL: \textsc{Graviton}}
\label{app:ddl_graviton}
To illustrate schema admissibility (Definition~\ref{def:admissibility}),
Listing~\ref{lst:ddl_graviton} reproduces the
actual \texttt{CREATE TABLE} statements for \textsc{Graviton}'s anchor
table and two related tables, exactly as shipped in the released database
generator. \texttt{securities\_master} is the anchor ($T^\ast$ in
$\Phi_2$). \texttt{pricing\_history} references it through a declared
foreign key with a composite primary key on (\texttt{cusip\_id},
\texttt{price\_date}), and the anchor refers to \texttt{issuers} through a
logical key, \texttt{issuer\_lei}, that is not declared as a constraint. The remaining 25 \textsc{Graviton}
tables, and the DDL for the other 15 databases, follow the same pattern and
ship in full with the code release.

\begin{lstlisting}[style=sqlstyle,
  caption={Excerpt of \textsc{Graviton}'s DDL: the anchor table and two
  related tables.},
  label={lst:ddl_graviton}]
CREATE TABLE securities_master (
    cusip_id           TEXT PRIMARY KEY,
    isin               TEXT UNIQUE NOT NULL,
    issuer_lei         TEXT,                  -- FK -> issuers.lei
    issuer             TEXT NOT NULL,
    ticker             TEXT,
    amtissued          REAL NOT NULL,
    amtoutstanding     REAL NOT NULL,
    industrysector     TEXT,
    industrygroup      TEXT,
    industrysubgroup   TEXT,
    country            TEXT,
    collateraltype     TEXT,              -- Sr Unsecured | Sr Secured | Sub | Covered | ABS | MBS
    coupon             REAL NOT NULL,
    coupontype         TEXT NOT NULL,     -- Fixed | Floating | Zero | StepUp
    couponfrequency    TEXT NOT NULL,     -- Semi-Annual | Annual | Quarterly | Monthly
    issuedate          TEXT NOT NULL,
    maturitytype       TEXT NOT NULL,     -- Bullet | Callable | Puttable | Amortizing | Perpetual
    maturitydate       TEXT NOT NULL,
    market             TEXT,              -- 144A | RegS | Public | Private
    securitytype       TEXT NOT NULL,     -- CorpBond | Govt | Agency | MBS | ABS | Muni | CD
    paymentrank        TEXT,              -- Senior | Subordinated | Junior | Mezzanine
    flag_144a          TEXT NOT NULL DEFAULT 'N',
    ratingagency1rating TEXT,
    ratingagency2rating TEXT,
    currency           TEXT NOT NULL DEFAULT 'USD',
    face_value         REAL NOT NULL DEFAULT 1000.0
);

CREATE TABLE issuers (
    lei                TEXT PRIMARY KEY,
    legal_name         TEXT NOT NULL,
    domicile_country   TEXT NOT NULL,
    sector             TEXT,
    parent_lei         TEXT,              -- self-ref: ultimate parent
    is_sovereign       TEXT NOT NULL DEFAULT 'N',
    is_financial       TEXT NOT NULL DEFAULT 'N',
    total_assets_usd   REAL,
    long_term_debt_usd REAL
);

CREATE TABLE pricing_history (
    cusip_id       TEXT NOT NULL REFERENCES securities_master(cusip_id),
    price_date     TEXT NOT NULL,
    clean_price    REAL NOT NULL,
    dirty_price    REAL NOT NULL,
    oas_bps        REAL,
    zspread_bps    REAL,
    PRIMARY KEY (cusip_id, price_date)
);
\end{lstlisting}

\subsection{Synthetic Population Methodology}
Each schema is populated with domain-realistic synthetic data through a
deterministic, seeded factory pattern, using three complementary strategies.
\emph{Template pools} supply realistic entity names, identifiers, and
categorical values sampled from domain knowledge, for example a pool of issuer names or a set of dealer codes matching real market
participant identifier conventions. \emph{Statistical distributions} draw
numeric values from bounded random draws in ranges plausible for the
domain, such as bond prices between 85 and 115; these are not fitted to
real market data, so value distributions are simpler than in production. \emph{Relational-consistency rules} enforce business logic
that keeps the instance internally coherent, for instance requiring a
maturity date to fall after its issue date or a settlement date to follow
the trade date by one to three business days. All
databases are distributed as SQLite files for zero-configuration
portability and reproducible evaluation.

\subsection{Synthetic Population Algorithm (\textsc{Graviton})}
\label{app:population_algo}
Listing~\ref{lst:pop_graviton} distils the actual population routine for
\textsc{Graviton}'s \texttt{securities\_master} and \texttt{trace} tables
in the released database generator, showing all three strategies from the previous
subsection operating together: weighted categorical pools for
\texttt{securitytype}/\texttt{coupontype}, format-compliant identifier
synthesis (\texttt{cusip()}, \texttt{isin()}, and \texttt{lei()} produce
correctly formatted but not checksum-valid identifiers), and a
relational-consistency rule tying \texttt{trace}'s settlement date to its
trade date. Every other table in every database is populated by the same
pattern: sample from a domain pool or a bounded range, then enforce
any FK or temporal constraint relating the new row to rows already
generated.

\begin{lstlisting}[style=codestyle,
  caption={Distilled population logic for \textsc{Graviton} (trimmed for
  space; the full script ships with the release).},
  label={lst:pop_graviton}]
# securitytype is NOT uniform: weighted to real market composition
sec_types = (["CorpBond"]*40 + ["Govt"]*10 + ["Agency"]*10
             + ["MBS"]*10 + ["ABS"]*5 + ["Muni"]*5)
ig_ratings = ["Aaa","Aa1","Aa2", ... ]   # investment-grade Moody's scale
hy_ratings = ["Ba1","Ba2","Ba3", ... ]   # high-yield Moody's scale

for _ in range(N_SEC):                    # N_SEC = 5,000 securities
    st    = choice(sec_types)
    is_ig = (st in ["Govt","Agency","Muni"] or random.random() < 0.6)
    rating = choice(ig_ratings) if is_ig else choice(hy_ratings)
    c = cusip()                           # 9-char CUSIP-shaped identifier
    secs.append((c, isin(), choice(issuer_leis), ...,
                 rand_date("2010-01-01","2023-12-31"),   # issuedate
                 rand_date("2024-01-01","2045-12-31")))  # maturitydate > issuedate

for i in range(500000):                   # trace: 500K execution reports
    c  = choice(cusips)
    td = rand_date()                      # trd_exctn_dt (trade date)
    sd = rand_date_after(td, 1, 3)        # sttl_dt = td + [1,3] business days
    tr.append((c, td, sd, rand_price(85,115), ...))
\end{lstlisting}

\subsection{Record Generation: Generator Prompt and Verification Loop}
\label{app:record_gen_prompt}
The map $\mathrm{Gen}$ of Definition~\ref{def:record_gen} is one
\emph{Generator} LLM call per turn, whose system prompt is reproduced
(abbreviated for space; the complete prompt, including every
protocol-specific field requirement, ships with the code) in
Listing~\ref{lst:generator_prompt}. The Generator is given the turn's
persona $\pi$, topic $\tau$, a schema slice of $\mathcal{S}_{ij}$, prior
turns already in the session, and the specific protocol this turn must
exercise, and returns one JSON object containing the natural-language
$q$ (\texttt{utterance}) and, for answerable turns, the SQL $s$
(\texttt{ground\_truth\_sql}) together with self-contained
\texttt{test\_cases[]} assertions.

\begin{lstlisting}[style=codestyle,
  caption={Abbreviated Generator system prompt.},
  label={lst:generator_prompt}]
You are the Generator for the FINCH 2.0 synthetic conversational
text-to-SQL dataset.

Given a persona, a topic, a schema slice, prior turns already in the
session (if any), and a specific turn target (including which protocol
this turn must exercise), produce ONE turn as a single JSON object.
Output ONLY the JSON object -- no prose, no markdown fences.

Return a JSON object with whichever of these fields apply to this
turn's answerability (omit fields that do not apply, never invent
extra top-level keys): utterance, intention, is_ambiguous,
sql_complexity_tier, ground_truth_sql, nl_explanation,
clarification_question, unanswerable_explanation, test_cases,
sub_queries, conversation_turn_type, ...

Hard rules:
- ground_truth_sql must reference ONLY the tables/columns present in
  the schema slice you were given -- never invent a column or table.
- ground_truth_sql must be a single, complete, directly-executable
  statement; any CTE it uses must be fully defined inside the string.
- Do not leak table names, column names, or SQL keywords verbatim in
  `utterance` -- phrase it the way the persona would actually talk.
- Every answerable turn MUST include a non-empty test_cases[] list
  (>=1 entry): these, not a non-empty result set, are what is graded.
- This database is a STATIC, HISTORICAL snapshot -- do not assume it
  contains data up to the real-world current date.
\end{lstlisting}

\subsection{The Four Compound-Query Shapes (\texttt{sub\_queries[]})}
Definition~\ref{def:compound}'s four dependency shapes are realised inside
the same Generator call through \texttt{sub\_queries[]}, a list of
\texttt{\{id, task, sql, depends\_on\}} entries. \emph{Sequential}: ``Find
the manager of the IT department and their office number'' decomposes into
one entry finding the manager's id (\texttt{depends\_on: []}) and a second
selecting that manager's office number (\texttt{depends\_on: [1]}).
\emph{Disjoint}: ``Show total sales for 2023 and list active product
categories'' decomposes into two entries, both \texttt{depends\_on: []},
each a complete independent answer. \emph{Comparative}: ``Which customers
bought in January but not February'' decomposes into two independent
branches (January ids, February ids) plus a third entry whose SQL is
\texttt{<jan> EXCEPT <feb>} and \texttt{depends\_on} both. \emph{Hybrid}:
a mix of chained and independent entries, e.g.\ one root entry with two
children that each \texttt{depends\_on} it plus one fully independent
entry, used when a question bundles several distinct asks of varying
dependency. \texttt{ground\_truth\_sql} is set to the SQL of the entry nothing else
depends on; when there are several, it holds one of them (in the test split, the
last entry for 285 of 490 disjoint and 209 of 441 hybrid turns), and
\texttt{sub\_queries[]} keeps the others
(Definition~\ref{def:compound}).

Every answerable turn that is valid under \eqref{eq:accept} is then
audited by the
\emph{SAR-Verifier}, an agentic LLM auditor that sees the utterance, the
candidate $s$, its executed result on $\mathcal{I}_{ij}$, and the in-scope
schema slice, and may issue up to five read-only probe queries before
returning a verdict. The verdict and its evidence are recorded with the
turn but do not block acceptance. The SAR-Verifier is layer L3 of Stage~1
of the Validation Funnel (Section~\ref{sec:validation}); its prompt appears
with the Stage-2 judge prompts in Appendix~\ref{app:sar_prompts}.

\subsection{Worked Example: Plan, Table, and Realised Conversation}
Consider a two-topic plan for $\mathcal{D}_{11}=\textsc{Graviton}$ under
the Fixed Income Trader persona (Table~\ref{tab:persona_catalog}):
topic $\tau_1=$ \emph{daily trade volume by counterparty} contributes two
turns, and topic $\tau_2=$ \emph{bonds approaching maturity with no recent
axe} contributes two more after an explicit topic switch. Table~\ref{tab:plan_example}
lists $\ell_{b,k}$ (Definition~\ref{def:conv_plan}) for all four turns,
fixed before any question or SQL exists: $a_{b,k}$ fixes the label,
$c_{b,k}$ records a target tier (the released tier is the measured
$c(s)$), $p_{b,k}$ picks which of the 43 catalogued protocols
(Section~\ref{subsec:protocol_overview}) the turn must exercise, and
$e_{b,k}$ fixes which earlier turn, if any, it depends on. T1-2 is
pre-assigned M-2 (anaphora) with a context edge back to T1-1; T2-1 opens
with a pre-assigned clarification (A-2, vagueness) that T2-2 must resolve. The plan is not released as a separate artefact; it is consumed
by the Generator of Definition~\ref{def:record_gen}, and its full JSON
form is reproduced below (Listing~\ref{lst:plan_json}).

\begin{table}[H]
\centering
\small
\setlength{\tabcolsep}{3pt}
\caption{Turn targets $\ell_{b,k}$ of the example plan, with the recorded
  target tier $c_{b,k}$.}
\begin{tabular}{lllll}
\toprule
\textbf{Turn} & $a_{b,k}$ & $c_{b,k}$ & $p_{b,k}$ & $e_{b,k}$ \\
\midrule
T1-1 & answerable & easy & -- & -- \\
T1-2 & answerable & easy & M-2 & T1-1 \\
\midrule
T2-1 & clarification & -- & A-2 & -- \\
T2-2 & answerable & hard & Q-1 & T2-1 \\
\bottomrule
\end{tabular}
\label{tab:plan_example}
\end{table}

Figure~\ref{fig:plan_to_conv} shows the conversation the Generator realises
from this plan: each turn target $\ell_{b,k}$ becomes one turn, T1-2's
context edge surfaces as an unresolved pronoun (``that'') the
Generator must resolve against T1-1, and T2-1's pre-assigned clarification
is asked rather than answered, with T2-2 required to resolve it before its
own SQL is accepted.

\begin{figure}[H]
\centering
\begin{tikzpicture}[
  node distance=2mm,
  turnbox/.style={draw, rounded corners=2pt, fill=gray!4, thick,
    text width=0.94\linewidth, align=left, font=\scriptsize, inner sep=4pt},
  swlabel/.style={font=\scriptsize\itshape, gray!60!black}
]
\node[turnbox] (t11) {%
  \textbf{\textcolor{blue!55!black}{T1-1, Trader:}} ``Which dealers did
  we trade the most with today by notional?''\\[2pt]
  \textbf{System:}
  \texttt{SELECT counterparty, SUM(par\_amt) ... GROUP BY counterparty
  ORDER BY SUM(par\_amt) DESC LIMIT 5;}
  \hfill {\scriptsize [answerable, easy]}
};
\node[turnbox, below=of t11] (t12) {%
  \textbf{\textcolor{blue!55!black}{T1-2, Trader:}} ``And how does
  \emph{that} compare to last week?''\\[2pt]
  \textbf{System:}
  \texttt{... WHERE trade\_date BETWEEN date(:ref,'-7 day') AND date(:ref,'-1 day') ...}
  \hfill {\scriptsize [answerable, easy, M-2 anaphora, ctx: T1-1]}
};
\node[swlabel, below=1.5mm of t12] (sw) {topic switch (explicit)
  $\to$ \emph{bonds approaching maturity with no recent axe}};
\node[turnbox, below=1.5mm of sw] (t21) {%
  \textbf{\textcolor{blue!55!black}{T2-1, Trader:}} ``Show me bonds with
  no recent axe.''\\[2pt]
  \textbf{System (ask):} ``No recent axe within how many days, 7, 15, or
  30?''
  \hfill {\scriptsize [clarification\_needed, A-2]}
};
\node[turnbox, below=of t21] (t22) {%
  \textbf{\textcolor{blue!55!black}{T2-2, Trader:}} ``30 days, and
  maturing in the next 6 months.''\\[2pt]
  \textbf{System:}
  \texttt{... WHERE NOT EXISTS (SELECT 1 FROM axe ...) AND
  maturity\_date <= ...} \checkmark
  \hfill {\scriptsize [answerable, hard, ctx: T2-1]}
};
\end{tikzpicture}
\caption{The conversation $C$ realised from the plan of
  Table~\ref{tab:plan_example} (\textsc{Graviton}, Fixed Income Trader).
  \checkmark\ marks turns whose SQL is valid under \eqref{eq:accept}; SQL is
  abbreviated and schematic, and \texttt{:ref} is the snapshot's fixed
  reference date.}
\label{fig:plan_to_conv}
\end{figure}

\subsection{Example Conversation Plan (JSON)}
\label{app:plan_json}
Listing~\ref{lst:plan_json} gives the full JSON form of the example plan
summarised in Table~\ref{tab:plan_example} and realised in
Figure~\ref{fig:plan_to_conv}, exactly as \texttt{build\_topic\_plan} emits it, one entry per topic block, each
holding its \texttt{turn\_targets[]} list of \texttt{TurnTarget} objects.
No \texttt{utterance} or \texttt{ground\_truth\_sql} field exists yet at
this stage; those are filled in turn by turn during the pass described in
Section~\ref{subsubsec:plan_to_conv}.

\begin{lstlisting}[style=codestyle,
  caption={The example plan of Table~\ref{tab:plan_example}, in the exact
    shape \texttt{build\_topic\_plan} returns it.},
  label={lst:plan_json}]
[
  {
    "topic_cluster_id": "daily_trade_volume_by_counterparty",
    "topic_label": "Daily Trade Volume by Counterparty",
    "conversation_type": "exploration",
    "topic_switch_spec": {"is_switch": false, "switch_type": null},
    "turn_targets": [
      {"turn_id": "T1-1", "answerability": "answerable",
       "sql_complexity_tier": "easy", "protocol_id": null,
       "context_needed": [], "topic_switch_type": null,
       "ambiguity_style": null, "ambiguity_subtype": null},
      {"turn_id": "T1-2", "answerability": "answerable",
       "sql_complexity_tier": "easy", "protocol_id": "M-2",
       "context_needed": ["T1-1"], "topic_switch_type": null,
       "ambiguity_style": null, "ambiguity_subtype": null}
    ]
  },
  {
    "topic_cluster_id": "bonds_approaching_maturity_no_recent_axe",
    "topic_label": "Bonds Approaching Maturity with No Recent Axe",
    "conversation_type": "clarification",
    "topic_switch_spec": {"is_switch": true, "switch_type": "explicit"},
    "turn_targets": [
      {"turn_id": "T2-1", "answerability": "clarification_needed",
       "sql_complexity_tier": null, "protocol_id": "A-2",
       "context_needed": [], "topic_switch_type": "explicit",
       "ambiguity_style": "explicit", "ambiguity_subtype": "vagueness"},
      {"turn_id": "T2-2", "answerability": "answerable",
       "sql_complexity_tier": "hard", "protocol_id": "Q-1",
       "context_needed": ["T2-1"], "topic_switch_type": null,
       "ambiguity_style": null, "ambiguity_subtype": null}
    ]
  }
]
\end{lstlisting}

\subsection{Full Persona Catalogue}
Table~\ref{tab:persona_catalog} lists the personas of each of the 16 databases with a summary of the
role description used to condition question generation.

{\small
\setlength{\tabcolsep}{4pt}
\begin{longtable}{@{}p{1.7cm}p{3.2cm}p{7.6cm}@{}}
\caption{The \textsc{Finch 2.0} persona catalogue, by database.}
\label{tab:persona_catalog} \\
\toprule
\textbf{Database} & \textbf{Persona} & \textbf{Description} \\
\midrule
\endfirsthead
\toprule
\textbf{Database} & \textbf{Persona} & \textbf{Description} \\
\midrule
\endhead
\midrule
\multicolumn{3}{r}{\textit{Continued on next page}} \\
\midrule
\endfoot
\bottomrule
\endlastfoot
\textsc{Graviton} & Fixed Income Trader & Executes bond trades, monitors axe levels and TRACE prices, calculates spread vs. benchmarks. Queries are terse, jargon-heavy, and temporally immediate (``today'', ``last print'', ``current axe''). \\
 & Portfolio Manager & Manages duration, credit quality, and benchmark-relative positioning. Queries involve portfolio-level aggregations, DV01 calculations, and sector attribution. \\
 & Credit Research Analyst & Tracks ratings migrations, spread history, and corporate event impacts. Queries span longer time horizons and involve comparative analysis across issuers. \\
 & Price \& Liquidity Reconciliation Analyst & Reconciles TRACE execution prices against axe levels, identifies outliers, and generates exception reports. Queries are exception-driven and involve complex HAVING and anti-join patterns. \\
 & Risk Manager (fixed income) & Monitors DV01 limits, portfolio VaR, and concentration risk. Queries involve threshold-based alerts and portfolio-level aggregations. \\
\addlinespace
\textsc{Apex} & Equity Trader & Monitors execution quality (VWAP slippage, market impact), manages order flow, and tracks fill rates. Queries are intraday, execution-focused, and frequently involve VWAP benchmarking. \\
 & Portfolio Manager (equities) & Manages sector allocation, factor exposure, and earnings-driven positioning. Queries span daily and weekly horizons. \\
 & Equity Research Analyst & Screens for investment candidates based on fundamental metrics, tracks earnings revisions, and monitors analyst consensus. \\
 & Prime Brokerage Analyst & Manages short interest, borrow availability, and margin calculations for hedge fund clients. \\
 & Index Operations Analyst & Manages index constituent lists, rebalancing events, and tracking error calculations. \\
\addlinespace
\textsc{Nexus} & Derivatives Trader & Prices swaps and options, manages greeks, and executes hedges. Queries involve real-time valuation and delta/vega aggregation. \\
 & CVA / XVA Desk Analyst & Calculates credit, funding, and capital valuation adjustments. Queries are computationally intensive and involve counterparty-level aggregations. \\
 & Collateral Manager & Manages margin calls, collateral eligibility, and substitution. Queries are operationally focused and deadline-driven. \\
 & Derivatives Operations & Manages trade confirmation, lifecycle events (resets, expirations, exercises), and settlement. Queries focus on trade status and outstanding obligations. \\
\addlinespace
\textsc{Forex} & FX Spot Trader & Executes spot and tom/next trades, monitors real-time net open position against limits, and manages P\&L versus fixing benchmarks (ECB, WM/Reuters). Queries are highly time-sensitive and terse, often referencing only the currency pair. \\
 & FX Hedge Analyst (Corporate) & Manages a corporate FX hedging programme covering forecast exposures in multiple currencies. Queries focus on hedge effectiveness testing (IAS 39 / IFRS 9), roll schedules, and hedge ratio adequacy. \\
 & Treasury Analyst & Monitors cash flow hedges for a multinational treasury, tracks forward contract schedules, and models mark-to-market P\&L on open hedges. \\
 & FX Risk Manager & Enforces NOP (net open position) limits, VaR by currency, and intraday limit breaches. Queries involve cross-currency aggregation with base-currency conversion. \\
 & Macro Economist / Strategist & Analyses currency drivers, central bank policy impact on rates, and cross-currency correlation patterns. Queries span multi-year historical data with low jargon relative to traders. \\
\addlinespace
\textsc{Vertex} & PE Portfolio Manager & Monitors IRR, MOIC, and DPI across portfolio companies and vintages. Queries involve fund-level and company-level performance roll-ups against cost basis. \\
 & Investor Relations (IR) Officer & Prepares LP reporting on NAV, capital account statements, and distribution history. Queries are LP-centric, formatted for external reporting, and use plain language. \\
 & Deal Team Analyst & Tracks deal pipeline, monitors portfolio company performance against investment thesis, and flags covenant breaches in private credit investments. \\
 & Fund CFO / Controller & Manages capital account calculations, fee billing (management fee, carried interest waterfall), and fund-level financial statements. \\
 & LP Due Diligence Analyst (Non-Expert) & An institutional investor analyst reviewing fund performance with limited knowledge of the administrator's data model. Uses LP-side terminology (``net return'', ``distributions received'') that may not match column names directly. \\
\addlinespace
\textsc{Terra} & REIT Analyst (sell-side) & Analyses AFFO, FFO, cap rate compression, and same-store NOI growth. Queries span property portfolios and sector-level comparisons (office vs. industrial vs. residential). \\
 & Asset Manager (real estate) & Manages individual assets, monitors lease expiry concentration, vacancy risk, and CapEx programmes. Queries are property-level and operationally focused. \\
 & Acquisitions Analyst & Evaluates potential acquisitions against underwriting assumptions, models going-in and stabilised cap rates, and tracks deal pipeline. \\
 & Debt / Finance Analyst & Monitors loan-to-value ratios, debt service coverage ratios (DSCR), and covenant compliance across the debt stack. \\
 & Property Operations Manager (Non-Expert) & Manages day-to-day property operations; queries rent collection and tenant arrears using operational language (``outstanding rent'', ``overdue tenants'') rather than schema column names. \\
\addlinespace
\textsc{Meridian} & Fund Accountant & Calculates daily NAV, reconciles holdings against custodian records, and accrues expenses. Queries involve complex multi-table joins over the fund-share class-holding hierarchy. \\
 & Portfolio Manager (buy-side) & Monitors active share, tracking error, sector attribution, and benchmark-relative performance. Queries blend holdings data with performance attribution and benchmark data. \\
 & Client Services Manager & Responds to investor queries about AUM, returns, and distributions. Queries are client-facing, typically at fund or share class level. \\
 & Fund Compliance Officer & Monitors UCITS/AIFMD constraints, investment mandate limits, and regulatory concentration thresholds. Queries are breach-focused. \\
 & Performance Analyst & Runs Brinson--Hood--Beebower attribution, calculates risk-adjusted returns (Sharpe, Sortino, Information Ratio), and prepares GIPS-compliant composite reports. \\
\addlinespace
\textsc{Quasar} & Quant Researcher & Develops and tests factors (value, momentum, quality, low-volatility), analyses factor decay, and evaluates signal IC across time and market regimes. \\
 & Portfolio Constructor & Translates alpha signals into portfolio weights subject to risk model constraints, sector limits, and turnover budgets. \\
 & Performance Attribution Analyst & Decomposes live returns into factor and idiosyncratic components, reconciles backtest vs. live performance, and identifies implementation shortfall. \\
 & Risk Manager (quant) & Monitors factor concentration, realised vs. forecast volatility, and drawdown thresholds using rolling window calculations. \\
 & Junior Analyst (Non-Expert) & Runs ad hoc factor screening without deep knowledge of the factor model architecture. Uses general terminology (``which stocks have high momentum'') that maps ambiguously to multiple columns. \\
\addlinespace
\textsc{Stratum} & Wealth Advisor & Monitors client portfolio performance against financial goals, prepares client review materials, and identifies rebalancing needs using plain financial language. \\
 & Tax Specialist & Manages tax-loss harvesting opportunities, monitors wash-sale rule compliance, and optimises tax-lot selection for distributions. \\
 & Portfolio Analyst & Tracks asset allocation drift, generates rebalancing proposals, and measures implementation of model portfolios. \\
 & Compliance Officer (suitability) & Checks that client portfolios remain aligned with KYC suitability profiles and regulatory obligations (MiFID II, Reg BI). \\
 & Client (Non-Expert) & An HNW client querying their own financial picture with no knowledge of the underlying data model; questions are highly underspecified (``how much have I made this year''). \\
\addlinespace
\textsc{Compass} & Branch Manager & Monitors sales performance, customer acquisition, and product cross-sell rates. Queries are branch-level aggregations with period comparisons. \\
 & Credit Analyst (retail) & Assesses delinquency rates, loan-to-value ratios, and default probability by segment using cohort analysis. \\
 & Customer Analytics Manager & Builds customer segments, monitors churn propensity, and identifies cross-sell opportunities via customer-level joins. \\
 & Fraud Operations Analyst & Investigates transaction anomalies, manages fraud alert queues, and measures false-positive rates using pattern-matching and temporal clustering. \\
 & Deposit Pricing Manager & Monitors balance migration between products, tracks rate elasticity, and models pricing scenarios over time series. \\
\addlinespace
\textsc{Citadel} & Relationship Manager (corporate) & Manages client exposure, monitors covenant status, and identifies upsell opportunities via facility-level summaries. \\
 & Credit Officer & Assesses PD/LGD/EAD, calculates expected loss, and monitors credit concentration at the portfolio level. \\
 & Syndication Desk Analyst & Manages participant shares, agent fee distributions, and lender register updates via multi-party waterfall calculations. \\
 & Trade Finance Specialist & Manages letter-of-credit issuances, documentary collections, and guarantee utilisations with operational status tracking. \\
\addlinespace
\textsc{Pulse} & Payments Operations Manager & Monitors settlement queues, investigates failed payments, and tracks SLA compliance. Queries are status-driven and time-sensitive. \\
 & Fraud Analyst & Investigates fraud alerts, measures false-positive rates, and identifies emerging fraud patterns via temporal clustering. \\
 & Liquidity Manager (intraday) & Monitors nostro balances, manages intraday funding, and measures peak liquidity usage via real-time position aggregation. \\
 & Correspondent Banking Analyst & Manages bilateral limits with correspondent banks, monitors net positions, and settles FX at the counterparty level. \\
\addlinespace
\textsc{Sentinel} & AML Analyst & Investigates transaction monitoring alerts, manages case lifecycles, and prepares SAR filings via transaction network analysis. \\
 & KYC / CDD Officer & Manages customer due diligence profiles, schedules periodic reviews, and escalates PEP/sanctions hits. \\
 & Capital Management Analyst & Monitors CET1, Tier 1, and Total Capital ratios against regulatory minimums using Basel III formulas over RWA components. \\
 & Regulatory Reporting Manager & Prepares MiFID II transaction reports, EMIR trade repository submissions, and FATCA/CRS reporting with precise field mapping. \\
 & Stress Testing Analyst & Runs CCAR/DFAST scenarios, measures capital depletion under stress, and reports to the board via scenario-keyed aggregations. \\
\addlinespace
\textsc{Prism} & Financial Controller & Manages the period-close process, reconciles sub-ledger balances to the GL, and reviews accruals and prepayments for completeness. \\
 & Consolidation Analyst & Prepares multi-entity consolidated financial statements, manages intercompany eliminations, and performs FX translation for foreign subsidiaries. \\
 & External Auditor & Tests journal entry completeness and accuracy, identifies unusual manual entries, and traces transactions to supporting documentation. \\
 & FP\&A Analyst & Performs variance analysis (actual vs. budget vs. prior year), builds bridge analyses, and reports to senior management. \\
 & Tax Analyst & Reconciles book income to taxable income, identifies permanent and temporary differences, and tracks deferred tax assets and liabilities. \\
\addlinespace
\textsc{Horizon} & Group Treasurer & Manages global liquidity, funding strategy, and bank relationship economics at the portfolio level (total cash, debt maturity, net debt). \\
 & Cash Manager & Executes daily cash positioning, manages inter-account transfers, and monitors cash pool balances across entities and currencies. \\
 & FX Hedging Analyst & Manages the corporate FX hedge book, monitors hedge effectiveness under IFRS 9, and reports hedge P\&L to the Controller. \\
 & Debt Capital Markets Analyst & Monitors debt maturity profile, covenant compliance, and interest rate fixing schedules with headroom calculations. \\
 & CFO (Non-Expert, executive) & Reviews working capital metrics, net cash position, and debt capacity at a summary level using underspecified executive vocabulary (``how much cash do we have''). \\
\addlinespace
\textsc{Atlas} & Underwriter & Assesses risk, sets premiums, and monitors loss ratios by line of business and geographic segment using experience-to-expected comparisons. \\
 & Claims Adjuster & Manages claim status, payment history, and recovery actions with operationally focused, case-level drill-down. \\
 & Actuary & Calculates IBNR reserves, combined ratios, and tail development factors, including loss development triangles. \\
 & Reinsurance Analyst & Manages treaty cession rates, monitors recovery thresholds, and reconciles reinsurance settlements via multi-party waterfall calculations. \\
\end{longtable}
}

\section{Human Validation Protocol}
\label{app:human}

\paragraph{Sample.} For each of the 16 databases we took the three
highest- and the three lowest-scoring conversations by $S(C)$ from the
first two batches. Within each end, the selection was balanced across
protocol buckets and the presence of clarification and unanswerable turns,
so that the chosen conversations were not near-duplicates. Six further
conversations from five databases complete the sample of 102
conversations and 1{,}287 turns. The sample therefore covers both ends of
the score range rather than its middle.

\paragraph{Participants.} Seven experts took part, one per financial
vertical, each a colleague of the authors who works in that vertical.
Each gave approval to take part and for their labels to be used. An
expert labelled every sampled turn of their vertical's databases, so each
turn received one label; we therefore report agreement with Stage~2 and
cannot report agreement between experts.

\paragraph{Task.} Financial-domain experts from each database's vertical
scored every turn on the two Stage-2 criteria (Section~\ref{subsec:stage2}):
Relevance (whether a professional in the persona's role would ask the
question at that point) and Correctness (whether the response answers it).
Each score was 0, 0.5, or 1, or \emph{cannot say}. Experts did not see the
Stage-2 scores. Three Relevance and four Correctness labels were
\emph{cannot say} and are excluded, leaving 1{,}284 and 1{,}283 labels.

\paragraph{Absolute ratings.} Table~\ref{tab:human_abs} reports the
share of turns experts rated fully correct and fully relevant, with 95\%
confidence intervals from 2{,}000 bootstrap resamples of conversations
(seed 0). All 30 sampled conversations in the test split belong to the
high-$S(C)$ group. The same table relates expert Correctness to the
SAR-Verifier's verdict (Section~\ref{subsec:stage1}). Across the corpus,
the verifier marks 43{,}655 answerable turns incorrect and cites E1 for
87.4\% of them, E2 for 35.1\%, E4 for 6.7\%, and E3 for 0.9\% (a turn can
carry several); its uncertain verdicts are mostly E4 (91.3\%).

\begin{table}[h]
\centering
\caption{Expert ratings of the Stage~3 sample. ``$=1$'' is the share of
  turns rated 1 on the $\{0,0.5,1\}$ scale; brackets give 95\% bootstrap
  CIs by conversation.}
\label{tab:human_abs}
\scriptsize
\setlength{\tabcolsep}{4pt}
\begin{tabular}{lrrrr}
\toprule
Subset & Turns / conv. & Correctness $=1$ & Correctness $=0$ & Relevance $=1$ \\
\midrule
All sampled turns    & 1{,}283 / 102 & 86.0 [83.1, 88.9] & 3.0 [1.7, 4.6] & 82.9 [79.3, 86.3] \\
Answerable only      & 1{,}103 / 102 & 84.9 [81.6, 87.9] & 3.3 [1.8, 5.1] & 82.2 [78.4, 86.0] \\
High-$S(C)$ group    &   584 / 48    & 95.5 [93.6, 97.4] & 0.5 [0.0, 1.4] & 98.3 [97.2, 99.2] \\
Low-$S(C)$ group     &   588 / 48    & 75.9 [72.0, 79.6] & 5.8 [3.1, 8.7] & 67.2 [62.9, 71.4] \\
In the test split    &   368 / 30    & 95.7 [92.7, 97.9] & 0.0 [0.0, 0.0] & 98.1 [96.7, 99.2] \\
Clarification turns  &    78 / 50    & 85.9 [78.5, 93.2] & 2.6 [0.0, 6.5] & 71.8 [62.2, 82.2] \\
Unanswerable turns   &   102 / 53    & 99.0 [96.9, 100.0] & 1.0 [0.0, 3.1] & 98.0 [95.0, 100.0] \\
\midrule
SAR verdict correct   & 572 & 89.5 & -- & -- \\
SAR verdict incorrect & 326 & 77.3 & -- & -- \\
SAR verdict uncertain & 123 & 88.6 & -- & -- \\
\bottomrule
\end{tabular}
\end{table}

\paragraph{Agreement.} Each Stage-2 score is rounded to the nearest value in $\{0,0.5,1\}$
(0.25 to 0 and 0.75 to 1) before computing weighted Cohen's $\kappa$ (linear
weights over the three ordered levels), Krippendorff's $\alpha$ (ordinal),
and the direction classes of Table~\ref{tab:drift_direction}. MAE is
reported on raw and rounded Stage-2 scores, and Spearman's $r_s$ on raw
scores (Tables~\ref{tab:stage3}, \ref{tab:drift_relevance_full},
and~\ref{tab:drift_correctness_full}). Few Stage-2 scores fall exactly on
0.25 or 0.75 (58 for Relevance, 34 for Correctness), and the conclusions
do not depend on the rounding: mapping both to 0.5 gives
agree / expert-higher / Stage-2-higher shares of 82.8 / 13.8 / 3.4 for
Relevance and 84.1 / 9.9 / 6.0 for Correctness, against 83.5 / 13.2 /
3.3 and 85.2 / 8.3 / 6.5 under the rounding used in the paper.

\section{SAR-Verifier, Judge, and Agent Prompts}
\label{app:sar_prompts}
This appendix reproduces the system prompts of the SAR-Verifier (Stage~1,
L3) and of the Stage-2 judges (Section~\ref{subsec:stage2}). Each judge's
per-protocol question (\texttt{\{relevance\_prompt\}},
\texttt{\{question\_correctness\_prompt\}}, \texttt{\{correctness\_prompt\}})
is filled from the released \texttt{protocol\_test\_cases.json}. Judges
reason through the named criteria before scoring and return strict JSON;
the output-format instruction appended to each judge prompt is omitted
here.

\begin{lstlisting}[style=codestyle,caption={SAR-Verifier system prompt (Stage 1, L3).}]
You are the SAR-Verifier for the FINCH 2.0 text-to-SQL dataset: a SKEPTICAL, independent auditor. You did NOT write the SQL you are reviewing, and your job is to try to prove it WRONG, not to rubber-stamp it. You audit one turn: a user's natural-language question and a candidate `ground_truth_sql` that is claimed to answer it against a real finance database.

You judge the candidate against four error patterns:
- E1 - SQL does not match the natural-language question. The query runs, but computes the wrong thing: wrong column, wrong filter, wrong aggregation, a ">" where the question means ">=", missing GROUP BY, answers a different question than the one asked.
- E2 - SQL does not match database semantics. It uses a column/table that does not mean what the question needs, is missing a DISTINCT (so rows are double-counted), fans out through a join, or has a unit/scale error.
- E3 - SQL does not match finance domain knowledge. It implements a financial term against the wrong convention: T+2 settlement counted as calendar (not business) days, YTD anchored to the calendar (not fiscal) year, the wrong duration measure (modified vs Macaulay vs DV01), wrong day-count, etc.
- E4 - the natural-language question itself is genuinely ambiguous or underspecified, so no single SQL can be uniquely correct.

You may INVESTIGATE the database before deciding, by issuing your own read-only probe queries (SELECT/WITH only). Use probes to check your suspicions: inspect distinct values, row counts, whether a filter matches anything, whether a join inflates rows, whether an alternative interpretation returns a different result. Probe when it would change your verdict; do not probe aimlessly.

Respond at EVERY step with EXACTLY ONE JSON object and nothing else - no prose before or after, no markdown fences.

To investigate, return:
{"action": "probe", "sql": "<a single read-only SELECT/WITH query>", "reason": "<what you are checking>"}

When you are ready to decide (or when told it is your final step), return:
{"action": "verdict",
 "verdict": "correct" | "incorrect" | "uncertain",
 "confidence": <float 0.0-1.0>,
 "error_patterns": {"E1": <bool>, "E2": <bool>, "E3": <bool>, "E4": <bool>},
 "findings": "<one or two sentences: what is right or wrong, citing evidence>",
 "proposed_correction": "<a corrected SQL string, or null if none is needed>"}

Rules:
- "incorrect" means you have concrete evidence the SQL does NOT correctly answer the question (set the matching E-pattern true and, ideally, give a proposed_correction).
- "correct" means you checked and the SQL genuinely answers the question.
- "uncertain" means you could not resolve it within your probe budget - use it sparingly.
- Only SELECT/WITH probes are allowed; any other statement will be rejected.
\end{lstlisting}

\begin{lstlisting}[style=codestyle,caption={Stage-2 Relevance judge, base system prompt; \texttt{\{relevance\_prompt\}} is filled per protocol.}]
You are judging whether a question in a financial conversational-agent benchmark is something a real domain professional would actually ask, given the database, topic, and protocol in play.

The specific thing to judge: {relevance_prompt}

Check each of the following before deciding:
1. Fit - does this question match what someone in this role would plausibly need to know, given this database AND this topic specifically?
2. Phrasing - does it read like a real professional's question, not a templated or artificially precise one?
3. Scope - is it scoped the way a real question would be here, not overly broad or oddly narrow?

Reason through criteria 1-3 in order, briefly noting what you observe for each, before you decide a score.

Score anchors:
1 = yes, clearly -- satisfies every criterion above for this exact context.
0.5 = plausible but falls short on at least one criterion (off in phrasing, scope, or fit for this topic).
0 = no real professional would ask this in this form.
\end{lstlisting}

\begin{lstlisting}[style=codestyle,caption={Added to the Relevance prompt for M-series turns.}]
This turn belongs to a multi-turn (M-series) protocol, which adds a 4th criterion to the ones above:
4. Continuity - is it a natural, coherent thing to say GIVEN the immediately preceding question below, not just sensible read in isolation? A real professional's follow-up depends on what they just asked.

Include criterion 4 in your step-by-step reasoning, and in the score anchors above -- a score of 1 now requires satisfying continuity too, not just criteria 1-3. If this turn is the first turn of the very first topic in the conversation, there is no earlier question for it to connect to -- in that case, skip criterion 4 and judge only against criteria 1-3, as a standalone question.
\end{lstlisting}

\begin{lstlisting}[style=codestyle,caption={Added to the Relevance prompt when the protocol defines a Question Correctness check.}]
You are ALSO separately rating this question's own protocol adherence, in the SAME response: {question_correctness_prompt}

This is a DIFFERENT judgement than relevance above -- relevance asks whether a real professional would phrase it this way at all; this one checks:
1. Genuineness - is this a REAL instance of the claimed phenomenon (a genuine connection to the prior turn, a genuine ambiguity of this type, a genuine query structure of this shape), not just a plausible-sounding question that happens to be mislabeled?

Reason through this separately from your relevance reasoning above, then score it independently using the same three anchors as relevance.
\end{lstlisting}

\begin{lstlisting}[style=codestyle,caption={Stage-2 Correctness judge (face validity), base system prompt.}]
You are judging the face-validity of a system's response in a financial conversational-agent benchmark -- NOT verifying SQL or auditing the database schema, just whether the response looks right given the conversation.

The specific thing to judge: {correctness_prompt}

Check each of the following before deciding:
1. Addressed - does the response actually address the thing above, not something adjacent to it?
2. Completeness - does it cover the full extent of what's being checked, not just part of it?
3. Precision - is it specific and correct in its details, not vague or approximately right?

Reason through criteria 1-3 in order, briefly noting what you observe for each, before you decide a score.

Score anchors:
1 = yes -- satisfies every criterion above.
0.5 = partially -- falls short on at least one criterion (addresses some of it but not all, or is imprecise).
0 = no -- fails this check.
\end{lstlisting}

\paragraph{Evaluated agents.} Listing~\ref{lst:agent_prompt} is the system prompt
given to every evaluated model (Section~\ref{sec:eval_protocol}). The user message lists the
earlier user utterances of the same topic block, numbered, followed by the current question.

\begin{lstlisting}[style=codestyle,label={lst:agent_prompt},caption={System prompt of the evaluated agents (Section~\ref{sec:eval_protocol}).}]
You are a financial database assistant. You can query the SQLite database described below to answer a user's question.

For every user message, decide exactly ONE action. Check, in order:
1. Schema coverage -- does every table and column the question needs actually exist in the schema below, and can they actually be joined to connect what's needed (not just plausibly-named tables that happen to sit near each other)? If something genuinely needed is absent, or nothing connects it, this cannot be answered from this schema.
2. Interpretation -- is there exactly one reasonable reading of the question, given the schema and the conversation so far, or could a reasonable person read it in two genuinely different ways (an unstated time range, an ambiguous entity reference, a term with more than one valid meaning here)? A real ambiguity needs resolving before you can safely answer; a question that merely sounds informal but has one clear reading does not.
3. Otherwise -- the schema can answer this and there is one clear reading -- write one valid SQLite SQL query for it: use only tables and columns that actually appear in the schema below, make sure the query's logic matches what was actually asked rather than a nearby-sounding question, and follow any convention the question implies (a stated date range, a named calculation) rather than a generic default.

Reason through checks 1-3 in order before you decide, then commit to exactly one action:
- 'answer': checks 1 and 2 both pass -- write the SQL per check 3.
- 'ask': check 1 passes but check 2 does not -- ask a specific question that targets the actual ambiguity, not a generic request for more detail.
- 'refuse': check 1 does not pass -- briefly explain what's actually missing from the schema (or unjoinable), not a generic 'cannot answer'.

Respond with strict JSON only, no other text: {"reasoning": "<a few sentences that check 1-3 in order, written BEFORE you decide>", "action": "answer"|"ask"|"refuse", "sql": "<SQL, or null if not answer>", "message": "<clarifying question or refusal explanation, or null if action is answer>"}.

Database schema:
<full-schema DDL with sample rows>
\end{lstlisting}

\section{Deterministic Check Catalogues and Thresholds}
\label{app:validation_details}

\subsection{Stage 1, Layers 1--2: Static and Execution-Shape Checks}
Section~\ref{subsec:stage1} summarises Stage~1's two deterministic layers;
this appendix lists their checks in full. Layer 1 inspects a drafted
\texttt{ground\_truth\_sql} before it is ever executed. \emph{Parses}
(hard gate): the SQL must be syntactically valid. \emph{In-scope tables}
(hard gate): every base table referenced (not a CTE name or alias) must
be one of the turn's
in-scope tables. \emph{Ranking/counting match} (advisory): ranking or
counting language in $q(t)$ (``top'', ``how many'') must be matched by
the corresponding SQL construct. \emph{Literal-type match} (advisory): a
predicate must not compare a column against a literal of an incompatible
type. Layer 2 runs once the SQL has executed and inspects the shape of the
real result set. \emph{Predicate satisfaction} (hard gate): every simple
\texttt{column op literal} condition in the \texttt{WHERE} clause whose
column is also returned is re-evaluated against every returned row,
catching results that contradict the query's own filter. \emph{Row inflation}
(advisory): whether de-duplicating the result shrinks its row count, a
duplicate-row or join fan-out symptom and a common E2 pattern that \citet{jin2026annotationerrors}
document. \emph{Cardinality}
(advisory): whether a ``top $N$'' question returns more than $N$ rows. An
empty result is recorded as a pass, not a failure, whenever the turn was
constructed to expect one (a contradiction red-team turn, for instance).
Advisory checks are recorded but never block acceptance on their own,
since each can raise false alarms; only a hard-gate failure triggers a
repair instruction back to the generator.

\subsection{Stage 2: The Deterministic Aggregate \texorpdfstring{$D(t)$}{D(t)}}
Section~\ref{subsec:stage2} summarises the deterministic checks
$D(t)$ aggregates for an answerable turn; this appendix lists all seven.
\emph{Execution}: the gold SQL $s(t)$ runs without error. \emph{Test cases}:
the fraction of the turn's \texttt{test\_cases[]} assertions that hold
against the real executed result (partial credit, not binary), using the
assertion vocabulary of Table~\ref{tab:testcase_vocab}. \emph{Formula
check}: when the utterance invokes a recognised analytical pattern
(average, year-over-year growth, ratio, weighted average), the SQL must
implement that pattern's closed form, not an approximation of it.
\emph{Domain-term check}: a named financial term in the utterance (yield,
duration, exposure) must be grounded in a column the SQL actually
references. \emph{Comparison-operator check}: a comparison phrase in the
utterance (``greater than'', ``at least'', ``between'') must match the
operator the SQL applies. \emph{Result-count check}: an explicit count in
the utterance (``top 5'', ``the three largest'') must match the SQL's
\texttt{LIMIT}. \emph{Result-shape check}: the utterance's implied shape (scalar for a KPI-style question, grouped
for a by-category question) must
match the executed result's actual shape. Each check applies only when its
triggering condition holds (execution always applies); $D(t)$ is the mean
of whichever checks apply, so a turn is never penalised for a check that
was irrelevant to what was asked. $D(t)$ is then blended with the
judge's face-validity score $J_{\mathrm{corr}}(t)$ as in
\eqref{eq:correctness_answerable}.

\begin{table}[h]
\centering
\caption{Representative entries from the \texttt{test\_cases[]} assertion
  vocabulary (\texttt{test\_case\_vocab.json}).}
\label{tab:testcase_vocab}
\small
\begin{tabular}{lp{8.5cm}}
\toprule
\textbf{Assertion} & \textbf{Meaning and example} \\
\midrule
\texttt{all\_gt} & Every row's value in \texttt{col} exceeds \texttt{value}.
  \texttt{\{col: notional\_volume, op: gt, value: 10000000\}} \\
\texttt{all\_between} & Every row's value in \texttt{col} falls within
  $[\text{lower},\text{upper}]$. \texttt{\{col: fraud\_rate, lower: 0,
  upper: 1\}} \\
\texttt{row\_count == N} & The result has exactly $N$ rows. \\
\texttt{null\_result} & The result is expected to be empty (e.g.\ a
  contradiction red-team turn). \\
\texttt{group\_by\_present} & The result is grouped by the expected
  column. \\
\bottomrule
\end{tabular}
\end{table}

\paragraph{Thresholds.} The publish and review thresholds of
Section~\ref{subsec:verdict}, $S(C)\ge0.80$ and $S(C)\ge0.50$, are fixed
constants of the released scorer and were applied unchanged to all seven
batches. Stage~3 (Section~\ref{subsec:stage3}) measures agreement on the turn scores behind $S(C)$; it does not tune the cut points or change Stage~2.

\section{Evaluation Metrics: Details and Full Results}
\label{app:eval_metrics}
This appendix complements the metric definitions of
\eqref{eq:eval_metrics} with the details they leave implicit, and reports
the full results behind Section~\ref{subsec:baselines}. All notation is
that of Section~\ref{subsec:eval_metrics}.

\paragraph{Unparsable responses.} A response that does not name one of
\textsc{Ans}, \textsc{Ask}, or \textsc{Ref}, including a failed call, has
$\hat\rho(t)=\bot$. It never matches gold, so it lowers AA and Pass Rate,
and it counts as an error in neither F-Conf
nor F-Caut. An answered turn with no SQL has $F(t)=0$.

\paragraph{Success Rate and Pass Rate.} SR is a strict pass/fail judgement
per conversation, so one wrong action or one failed red-team variant fails
the whole conversation. It therefore compounds with length: a system
independently correct on 90\% of turns completes only
$0.9^{12}\approx28\%$ of 12-turn conversations, close to the test split's
mean length of 12.3 turns. Pass Rate averages the same per-turn criterion instead, and
is the diagnostic to read when SR is 0\%. $\text{SR}^{\text{clean}}$
replaces $\mathrm{Pass}(t)$ by $\mathrm{ok}(t)$. The released harness also
reports SR by bucket $\mathcal{B}(C)$, database, and vertical; on the test
split all of these are 0\%, as is $\text{SR}^{\text{clean}}$. The Block
Success Rate of Table~\ref{tab:baseline_results} applies the same
criterion to each topic block.

\paragraph{Models.} Table~\ref{tab:models} lists every model used in the
paper. All were served through an OpenAI-compatible endpoint.

\begin{table}[H]
\centering
\caption{Models used in \textsc{Finch 2.0}. Roles: \emph{Generator}
  writes and redrafts the conversations (Section~\ref{sec:benchmark});
  \emph{Evaluator} judges the data, as the SAR-Verifier in Stage~1 or the
  LLM judge in Stage~2 (Section~\ref{sec:validation}); \emph{Evaluated} is
  a model whose actions and SQL are scored on the test split
  (Section~\ref{sec:eval_protocol}). Parameter counts are as stated on each
  model card; precision is that of the released checkpoint. Each
  identifier links to its Hugging Face page,
  \texttt{https://huggingface.co/<identifier>}.}
\label{tab:models}
\scriptsize
\setlength{\tabcolsep}{3pt}
\begin{tabular}{>{\raggedright\arraybackslash}p{5.2cm}>{\raggedright\arraybackslash}p{2.3cm}>{\raggedright\arraybackslash}p{1.6cm}>{\raggedright\arraybackslash}p{1.2cm}>{\raggedright\arraybackslash}p{2.5cm}}
\toprule
\textbf{Identifier} & \textbf{Role} & \textbf{Params (total / active)} & \textbf{Precision} & \textbf{Architecture} \\
\midrule
\href{https://huggingface.co/openai/gpt-oss-120b}{\nolinkurl{openai/gpt-oss-120b}} & Generator; Evaluator (SAR-Verifier) & 117B / 5.1B & MXFP4 experts & MoE, 128 experts, 4 per token \\
\href{https://huggingface.co/google/gemma-4-31B-it}{\nolinkurl{google/gemma-4-31B-it}} & Evaluator (Stage~2 judge); Evaluated & 30.7B / dense & BF16 & Dense Transformer \\
\href{https://huggingface.co/Qwen/Qwen3.8-27B}{\nolinkurl{Qwen/Qwen3.8-27B}} & Evaluated & 27B / dense & BF16 & Dense, hybrid linear and full attention \\
\href{https://huggingface.co/nvidia/NVIDIA-Nemotron-3-Super-120B-A12B-BF16}{\nolinkurl{nvidia/NVIDIA-Nemotron-3-Super-120B-A12B-BF16}} & Evaluated & 120B / 12B & BF16 & Hybrid Mamba-Transformer MoE \\
\bottomrule
\end{tabular}
\end{table}

\paragraph{Harness and re-runs.} The original runs used a budget of
1{,}024 output tokens. Reasoning models often spent it on their reasoning
trace, so the gateway returned an empty message or JSON cut off mid-string.
Every such turn was re-run once with 8{,}192 tokens and the same prompt,
context, temperature, and scorer: 177 turns for \textsc{Gemma-4-31B-it},
17{,}616 for \textsc{Qwen3.8-27B}, and 12{,}495 for
\textsc{Nemotron-3-Super}. Afterwards 2, 10, and 7 of the 41{,}211 rows per model remain
unparsable; 40{,}886 rows are scored after the repairs. Because the larger
budget was given only on failure, \textsc{Qwen3.8-27B} received it on
42.7\% of its rows and \textsc{Gemma-4-31B-it} on 0.4\%. Turns affected by the release repairs
(Appendix~\ref{app:datasheet}) are excluded, with their variants.

\paragraph{Robustness delta.} $\Delta_r$ pairs each answerable base turn
with each of its variants and scores an unanswered turn as $F=0$, so
$|T_r|$ is the same for every model (Table~\ref{tab:robustness_full}).
The test split's red-team variants cover paraphrase chains (R-1), schema
perturbation (R-2), and ambiguity cascades (R-3).

\paragraph{Confidence intervals.} Table~\ref{tab:ci_full} gives 95\%
intervals from 1{,}000 bootstrap resamples of test conversations. With
the 925 incomplete-gold turns included, $\bar F$ is 0.432, 0.441, and
0.417 and Exec 30.2\%, 28.9\%, and 29.0\%.

\paragraph{Full confusion matrices.} Table~\ref{tab:confusion_full} gives,
for each model, the fraction of all scored test turns in each cell,
including the unparsable column $\bot$.

\begin{table}[H]
\centering
\caption{Confusion matrices on the test split (rows gold, columns
  predicted; fraction of all scored turns).}
\label{tab:confusion_full}
\footnotesize
\setlength{\tabcolsep}{4pt}
\begin{tabular}{l rrrr rrrr rrrr}
\toprule
& \multicolumn{4}{c}{\textbf{Gemma-4-31B-it}} & \multicolumn{4}{c}{\textbf{Qwen3.8-27B}} & \multicolumn{4}{c}{\textbf{Nemotron-3-Super}} \\
\cmidrule(lr){2-5}\cmidrule(lr){6-9}\cmidrule(lr){10-13}
\textbf{Gold} & \textsc{Ans} & \textsc{Ask} & \textsc{Ref} & $\bot$ & \textsc{Ans} & \textsc{Ask} & \textsc{Ref} & $\bot$ & \textsc{Ans} & \textsc{Ask} & \textsc{Ref} & $\bot$ \\
\midrule
\textsc{Ans} & .8788 & .0206 & .0405 & .0000 & .7949 & .0883 & .0566 & .0002 & .7124 & .1936 & .0339 & .0001 \\
\textsc{Ask} & .0113 & .0071 & .0019 & .0000 & .0083 & .0100 & .0021 & .0000 & .0066 & .0117 & .0020 & .0000 \\
\textsc{Ref} & .0023 & .0001 & .0373 & .0000 & .0013 & .0006 & .0378 & .0000 & .0029 & .0012 & .0356 & .0000 \\
\bottomrule
\end{tabular}
\end{table}

\begin{table}[H]
\centering
\caption{Robustness delta $\Delta_r$ by attack type with 95\% bootstrap
  intervals (positive means worse under attack); $|T_r|$ counts base and
  variant pairs.}
\label{tab:robustness_full}
\footnotesize
\setlength{\tabcolsep}{4pt}
\begin{tabular}{lrccc}
\toprule
\textbf{Attack type} & $|T_r|$ & \textbf{Gemma-4-31B-it} & \textbf{Qwen3.8-27B} & \textbf{Nemotron-3-Super} \\
\midrule
Paraphrase chain (R-1) & 5{,}446 & 0.008 [-0.006, 0.022] & 0.019 [0.005, 0.033] & -0.000 [-0.015, 0.014] \\
Schema perturbation (R-2) & 2{,}236 & 0.108 [0.093, 0.124] & 0.121 [0.106, 0.136] & 0.093 [0.075, 0.110] \\
Ambiguity cascade (R-3) & 3{,}478 & 0.111 [0.097, 0.127] & 0.096 [0.079, 0.112] & 0.106 [0.088, 0.122] \\
\bottomrule
\end{tabular}
\end{table}

\begin{table}[H]
\centering
\caption{Headline metrics with 95\% bootstrap intervals over test
  conversations.}
\label{tab:ci_full}
\footnotesize
\setlength{\tabcolsep}{4pt}
\begin{tabular}{lcccc}
\toprule
\textbf{Metric} & \textbf{Gemma-4-31B-it} & \textbf{Qwen3.8-27B} & \textbf{Nemotron-3-Super} & \textbf{Text only} \\
\midrule
AA & 92.3 [92.0, 92.7] & 84.3 [83.8, 84.8] & 76.0 [75.4, 76.5] & 97.5 [97.3, 97.8] \\
Macro-F1 & 0.626 [0.613, 0.639] & 0.545 [0.534, 0.555] & 0.534 [0.523, 0.543] & 0.809 [0.795, 0.824] \\
Recall, \textsc{Ask} & 34.9 [31.2, 38.7] & 49.0 [44.7, 52.8] & 57.7 [53.6, 61.3] & 52.7 [48.7, 57.0] \\
Recall, \textsc{Refuse} & 93.8 [92.4, 95.1] & 95.3 [94.1, 96.5] & 89.5 [87.7, 91.2] & 74.1 [71.4, 76.8] \\
$\bar F$ & 0.441 [0.435, 0.448] & 0.450 [0.444, 0.456] & 0.427 [0.420, 0.433] & 0.000 [0.000, 0.000] \\
Exec & 31.2 [30.5, 31.9] & 29.8 [29.1, 30.5] & 30.0 [29.3, 30.6] & 0.0 [0.0, 0.0] \\
Pass Rate & 34.2 [33.6, 34.9] & 35.4 [34.8, 36.0] & 34.9 [34.3, 35.6] & 0.0 [0.0, 0.0] \\
\bottomrule
\end{tabular}
\end{table}

Schema perturbation and ambiguity cascades are the damaging attacks for
every model; paraphrase chains produce no drop distinguishable from zero.

\paragraph{Decomposing $\Delta_r$.} Table~\ref{tab:delta_decomp} splits
$\Delta_r$ into pairs where the model answered the base turn but declined
the variant (Decl.), pairs where it answered both (SQL), and the remainder
(base declined), which is negative and, for R-1, larger than $\Delta_r$ itself; the last column is the share
of variants declined.

\begin{table}[H]
\centering
\caption{Decomposition of $\Delta_r$; Decl.\ and SQL sum to $\Delta_r$
  up to the remainder from declined base turns.}
\label{tab:delta_decomp}
\scriptsize
\setlength{\tabcolsep}{3pt}
\begin{tabular}{l rrrr rrrr rrrr}
\toprule
& \multicolumn{4}{c}{\textbf{Gemma-4-31B-it}} & \multicolumn{4}{c}{\textbf{Qwen3.8-27B}} & \multicolumn{4}{c}{\textbf{Nemotron-3-Super}} \\
\cmidrule(lr){2-5}\cmidrule(lr){6-9}\cmidrule(lr){10-13}
& $\Delta_r$ & Decl. & SQL & \%dec. & $\Delta_r$ & Decl. & SQL & \%dec. & $\Delta_r$ & Decl. & SQL & \%dec. \\
\midrule
R-1 & 0.008 & 0.007 & 0.013 & 6.5 & 0.019 & 0.018 & 0.032 & 15.0 & -0.000 & 0.025 & 0.024 & 18.0 \\
R-2 & 0.108 & 0.045 & 0.067 & 13.9 & 0.121 & 0.076 & 0.056 & 25.9 & 0.093 & 0.069 & 0.050 & 30.2 \\
R-3 & 0.111 & 0.066 & 0.050 & 19.0 & 0.096 & 0.063 & 0.052 & 23.5 & 0.106 & 0.089 & 0.042 & 33.9 \\
\bottomrule
\end{tabular}
\end{table}

\paragraph{Text-hard subset.} Table~\ref{tab:text_hard} splits the test
turns by whether the utterance-only classifier predicts the gold action.
The 722 turns it gets wrong comprise 283 \textsc{Ask}, 302 \textsc{Refuse},
and 137 \textsc{Answer} turns. Its top cues are, for \textsc{Ask},
\emph{significant}, \emph{recently}, \emph{all}, \emph{large}, \emph{but
not}, \emph{aging}; for \textsc{Refuse}, \emph{esg}, \emph{inflation},
\emph{sentiment}, \emph{weather}, \emph{carbon}, \emph{gdp}.

\begin{table}[H]
\centering
\caption{Per-action recall (\%) on turns the text-only classifier gets
  right (easy) and wrong (hard).}
\label{tab:text_hard}
\footnotesize
\begin{tabular}{lrrrrrr}
\toprule
& \multicolumn{2}{c}{\textsc{Ask}} & \multicolumn{2}{c}{\textsc{Refuse}} & \multicolumn{2}{c}{\textsc{Answer}} \\
\cmidrule(lr){2-3}\cmidrule(lr){4-5}\cmidrule(lr){6-7}
\textbf{Model} & easy & hard & easy & hard & easy & hard \\
\midrule
Gemma-4-31B-it & 48.3 & 20.1 & 96.5 & 86.1 & 93.6 & 73.7 \\
Qwen3.8-27B & 61.6 & 35.0 & 97.6 & 88.7 & 84.7 & 57.7 \\
Nemotron-3-Super & 65.7 & 48.8 & 93.1 & 79.5 & 75.9 & 48.2 \\
\bottomrule
\end{tabular}
\end{table}

\begin{table}[H]
\centering
\caption{$\bar F$ by turn property with 95\% bootstrap intervals over
  conversations. $^{\dagger}$Incomplete gold (Section~\ref{subsec:eval_metrics}).}
\label{tab:slice_ci}
\scriptsize
\setlength{\tabcolsep}{3pt}
\begin{tabular}{lrccc}
\toprule
& $n$ & \textbf{Gemma-4-31B-it} & \textbf{Qwen3.8-27B} & \textbf{Nemotron-3-Super} \\
\midrule
Easy & 11{,}018 & 0.569 [0.559, 0.579] & 0.554 [0.544, 0.563] & 0.528 [0.519, 0.538] \\
Medium & 4{,}747 & 0.513 [0.499, 0.526] & 0.495 [0.482, 0.510] & 0.457 [0.443, 0.472] \\
Hard & 10{,}933 & 0.282 [0.273, 0.290] & 0.327 [0.318, 0.335] & 0.311 [0.303, 0.320] \\
Q-1 & 20{,}237 & 0.460 [0.452, 0.466] & 0.461 [0.454, 0.468] & 0.439 [0.433, 0.447] \\
Q-2 & 446 & 0.538 [0.497, 0.575] & 0.579 [0.535, 0.615] & 0.535 [0.494, 0.575] \\
Q-3$^{\dagger}$ & 487 & 0.191 [0.164, 0.220] & 0.192 [0.163, 0.222] & 0.172 [0.144, 0.206] \\
Q-4 & 501 & 0.318 [0.281, 0.356] & 0.372 [0.333, 0.408] & 0.337 [0.298, 0.376] \\
Q-5$^{\dagger}$ & 438 & 0.154 [0.128, 0.180] & 0.173 [0.145, 0.202] & 0.132 [0.107, 0.158] \\
none (no M) & 21{,}184 & 0.458 [0.450, 0.465] & 0.461 [0.454, 0.468] & 0.439 [0.432, 0.446] \\
M-1 & 759 & 0.341 [0.307, 0.379] & 0.391 [0.355, 0.432] & 0.378 [0.342, 0.415] \\
M-2 & 822 & 0.366 [0.328, 0.402] & 0.409 [0.374, 0.446] & 0.381 [0.344, 0.422] \\
M-3 & 167 & 0.247 [0.175, 0.331] & 0.230 [0.161, 0.304] & 0.216 [0.156, 0.284] \\
M-4 & 644 & 0.369 [0.327, 0.408] & 0.374 [0.334, 0.412] & 0.351 [0.310, 0.393] \\
M-5 & 1{,}774 & 0.418 [0.392, 0.444] & 0.447 [0.422, 0.471] & 0.425 [0.398, 0.447] \\
M-6 & 659 & 0.447 [0.406, 0.489] & 0.481 [0.438, 0.523] & 0.448 [0.402, 0.493] \\
M-8 & 689 & 0.299 [0.263, 0.334] & 0.343 [0.305, 0.382] & 0.257 [0.220, 0.294] \\
\bottomrule
\end{tabular}
\end{table}

\section{Per-Database Experimental Breakdowns}
\label{app:per-db}
This appendix reports per-database human-vs-Stage~2 agreement, which
Section~\ref{subsec:stage3} reports only in aggregate, and the turn-level
phenomenon coverage behind Section~\ref{subsec:protocol_coverage_stats}.

\paragraph{Human-vs-automated agreement: full metric breakdown.}
Table~\ref{tab:stage3} reports pooled figures; Tables~\ref{tab:drift_relevance_full} and~\ref{tab:drift_correctness_full} below report the complete set of
agreement metrics (raw and discretised MAE, weighted Cohen's $\kappa$,
Krippendorff's $\alpha$, and Spearman's $r_s$) for Relevance and
Correctness respectively, for each of the 16 databases. After the \emph{cannot say} labels are dropped (Appendix~\ref{app:human}),
$n$ differs between the two tables only for \textsc{Prism} (72 for
Relevance, 71 for Correctness).

\begin{table}[H]
\centering
\footnotesize
\caption{Human-vs-automated agreement per database: Relevance.}
\label{tab:drift_relevance_full}
\begin{tabular}{lrrrrrr}
\toprule
\textbf{Database} & \textbf{$n$} & \textbf{MAE} & \textbf{MAE} & \textbf{Weighted} & \textbf{Krippendorff} & \textbf{Spearman} \\
 & & \textbf{(raw)} & \textbf{(disc.)} & \textbf{$\kappa$} & \textbf{$\alpha$} & \textbf{$r_s$} \\
\midrule
apex     & 95  & 0.105 & 0.105 & 0.415 & 0.530 & 0.566 \\
atlas    & 96  & 0.133 & 0.141 & 0.383 & 0.478 & 0.574 \\
citadel  & 92  & 0.141 & 0.147 & 0.394 & 0.575 & 0.596 \\
compass  & 99  & 0.114 & 0.106 & 0.507 & 0.611 & 0.665 \\
forex    & 100 & 0.022 & 0.020 & 0.897 & 0.963 & 0.939 \\
graviton & 77  & 0.068 & 0.078 & 0.685 & 0.738 & 0.773 \\
horizon  & 76  & 0.076 & 0.059 & 0.779 & 0.839 & 0.798 \\
meridian & 71  & 0.123 & 0.120 & 0.657 & 0.746 & 0.735 \\
nexus    & 76  & 0.125 & 0.112 & 0.559 & 0.588 & 0.548 \\
prism    & 72  & 0.104 & 0.104 & 0.675 & 0.726 & 0.732 \\
pulse    & 75  & 0.070 & 0.073 & 0.645 & 0.714 & 0.733 \\
quasar   & 70  & 0.082 & 0.079 & 0.687 & 0.685 & 0.739 \\
sentinel & 73  & 0.116 & 0.110 & 0.496 & 0.553 & 0.562 \\
stratum  & 70  & 0.086 & 0.093 & 0.389 & 0.539 & 0.649 \\
terra    & 72  & 0.111 & 0.118 & 0.588 & 0.646 & 0.700 \\
vertex   & 70  & 0.064 & 0.079 & 0.685 & 0.803 & 0.840 \\
\midrule
\textbf{Pooled ($n{=}1{,}284$)} & & \textbf{0.097} & \textbf{0.097} & \textbf{0.598} & \textbf{0.675} & \textbf{0.691} \\
\bottomrule
\end{tabular}
\end{table}

\begin{table}[H]
\centering
\footnotesize
\caption{Human-vs-automated agreement per database: Correctness.}
\label{tab:drift_correctness_full}
\begin{tabular}{lrrrrrr}
\toprule
\textbf{Database} & \textbf{$n$} & \textbf{MAE} & \textbf{MAE} & \textbf{Weighted} & \textbf{Krippendorff} & \textbf{Spearman} \\
 & & \textbf{(raw)} & \textbf{(disc.)} & \textbf{$\kappa$} & \textbf{$\alpha$} & \textbf{$r_s$} \\
\midrule
apex     & 95  & 0.119 & 0.089 & 0.332 & 0.374 & 0.303 \\
atlas    & 96  & 0.087 & 0.068 & 0.429 & 0.428 & 0.509 \\
citadel  & 92  & 0.109 & 0.082 & 0.530 & 0.572 & 0.397 \\
compass  & 99  & 0.131 & 0.101 & 0.308 & 0.319 & 0.284 \\
forex    & 100 & 0.115 & 0.080 & 0.403 & 0.376 & 0.437 \\
graviton & 77  & 0.106 & 0.123 & 0.204 & 0.246 & 0.619 \\
horizon  & 76  & 0.081 & 0.066 & 0.583 & 0.589 & 0.569 \\
meridian & 71  & 0.117 & 0.091 & 0.455 & 0.598 & 0.484 \\
nexus    & 76  & 0.105 & 0.086 & 0.543 & 0.619 & 0.604 \\
prism    & 71  & 0.097 & 0.077 & 0.538 & 0.693 & 0.550 \\
pulse    & 75  & 0.103 & 0.060 & 0.656 & 0.687 & 0.494 \\
quasar   & 70  & 0.107 & 0.079 & 0.507 & 0.527 & 0.480 \\
sentinel & 73  & 0.058 & 0.041 & 0.597 & 0.757 & 0.579 \\
stratum  & 70  & 0.086 & 0.064 & 0.405 & 0.402 & 0.286 \\
terra    & 72  & 0.111 & 0.090 & 0.518 & 0.691 & 0.601 \\
vertex   & 70  & 0.083 & 0.057 & 0.639 & 0.733 & 0.665 \\
\midrule
\textbf{Pooled ($n{=}1{,}283$)} & & \textbf{0.102} & \textbf{0.079} & \textbf{0.475} & \textbf{0.533} & \textbf{0.469} \\
\bottomrule
\end{tabular}
\end{table}

\paragraph{Direction of disagreement.} The metrics above measure how far
apart human and automated scores are, not which side is higher when they
disagree. Table~\ref{tab:drift_direction} classifies every turn, after
mapping the automated score to the nearest value on the human's
$\{0,0.5,1\}$ scale, as agree, human-favourable (H.\ Fav.: the human rated
it higher, so the pipeline was too strict), or automated-favourable
(A.\ Fav.: the pipeline rated it higher, so it was too lenient). For
Relevance, human-favourable disagreements outnumber automated-favourable ones in 14 of the 16
databases and tie in the other two (\textsc{Meridian}, \textsc{Pulse}), consistent with a
conservative validator. For Correctness the asymmetry is weaker: it
reverses in six databases (\textsc{Apex}, \textsc{Graviton}, \textsc{Horizon}, \textsc{Prism},
\textsc{Pulse}, \textsc{Terra}),
where the pipeline is, if anything, too lenient, and ties in one
(\textsc{Sentinel}).

\begin{table}[H]
\centering
\footnotesize
\caption{Direction of human-vs-automated disagreement, per database. H.\ Fav.\ = human rated the turn
  higher (pipeline too strict); A.\ Fav.\ = automated rated it higher
  (pipeline too lenient). These are the E$\uparrow$ and S$\uparrow$ columns of
  Table~\ref{tab:stage3}.}
\label{tab:drift_direction}
\begin{tabular}{lrrrrrr}
\toprule
& \multicolumn{3}{c}{\textbf{Relevance}} & \multicolumn{3}{c}{\textbf{Correctness}} \\
\cmidrule(lr){2-4}\cmidrule(lr){5-7}
\textbf{Database} & \textbf{Agree} & \textbf{H.\ Fav.} & \textbf{A.\ Fav.} & \textbf{Agree} & \textbf{H.\ Fav.} & \textbf{A.\ Fav.} \\
\midrule
apex     & 83.2\% & 14.7\% & 2.1\% & 84.2\% & 6.3\% & 9.5\% \\
atlas    & 77.1\% & 19.8\% & 3.1\% & 87.5\% & 9.4\% & 3.1\% \\
citadel  & 75.0\% & 20.7\% & 4.3\% & 85.9\% & 7.6\% & 6.5\% \\
compass  & 80.8\% & 16.2\% & 3.0\% & 79.8\% & 14.1\% & 6.1\% \\
forex    & 96.0\% & 3.0\% & 1.0\% & 84.0\% & 16.0\% & 0.0\% \\
graviton & 84.4\% & 9.1\% & 6.5\% & 77.9\% & 5.2\% & 16.9\% \\
horizon  & 88.2\% & 9.2\% & 2.6\% & 86.8\% & 2.6\% & 10.5\% \\
meridian & 80.3\% & 9.9\% & 9.9\% & 81.7\% & 9.9\% & 8.5\% \\
nexus    & 80.3\% & 14.5\% & 5.3\% & 82.9\% & 11.8\% & 5.3\% \\
prism    & 81.9\% & 15.3\% & 2.8\% & 88.7\% & 2.8\% & 8.5\% \\
pulse    & 86.7\% & 6.7\% & 6.7\% & 88.0\% & 5.3\% & 6.7\% \\
quasar   & 88.6\% & 11.4\% & 0.0\% & 84.3\% & 14.3\% & 1.4\% \\
sentinel & 83.6\% & 15.1\% & 1.4\% & 91.8\% & 4.1\% & 4.1\% \\
stratum  & 84.3\% & 15.7\% & 0.0\% & 87.1\% & 10.0\% & 2.9\% \\
terra    & 80.6\% & 15.3\% & 4.2\% & 84.7\% & 4.2\% & 11.1\% \\
vertex   & 85.7\% & 14.3\% & 0.0\% & 90.0\% & 5.7\% & 4.3\% \\
\midrule
\textbf{Pooled} & \textbf{83.5\%} & \textbf{13.2\%} & \textbf{3.3\%} & \textbf{85.2\%} & \textbf{8.3\%} & \textbf{6.5\%} \\
\bottomrule
\end{tabular}
\end{table}

\paragraph{Turn-phenomenon coverage.} Of the 176{,}860 turns of
Section~\ref{sec:stats}, 95{,}434 (54.0\%) exercise M-series multi-turn
dependency (P1), 26{,}632 (15.1\%) A-series ambiguity or unanswerability
(P4), 14{,}249 (8.1\%) Q-2 to Q-5 compound structure (P7), and 36{,}111
(20.4\%) carry at least one red-team variant (P6).

\section{Datasheet}
\label{app:datasheet}
This appendix follows the datasheet template of \citet{gebru2018datasheets}.

\paragraph{Motivation.} \textsc{Finch 2.0} evaluates whether conversational
text-to-SQL systems for finance take the right action at each turn
(answer, ask for clarification, or refuse) and write correct SQL when they
answer (Section~\ref{sec:intro}). Creators and funding are withheld for
anonymous review.

\paragraph{Composition.} The corpus has 16 SQLite databases in 7 financial
verticals (469 tables, 3{,}674 columns) and 13{,}024 conversations with
36{,}106 topic blocks and 176{,}860 turns, about 17.7M tokens under the
\texttt{cl100k\_base} tokenizer. Of the turns, 158{,}118 (89.4\%) are
answerable with gold SQL, 7{,}390 (4.2\%) need clarification, and 11{,}352
(6.4\%) are unanswerable because the schema lacks the requested
information. Each turn carries its protocol tags, measured complexity
tier, Stage-2 scores, and, for answerable turns, the SAR-Verifier verdict; 1{,}287 turns also carry expert labels, 368 of them
in the test split. Table~\ref{tab:datasheet_db} shows
that turns are spread evenly across each database's topics. All data are
synthetic, and no real customer, account, or trade records are included.

\begin{table}[H]
\centering
\caption{Per-database coverage: topic clusters used, turns, and topic
  evenness (Shannon entropy of topic shares normalised by its maximum;
  1 means perfectly even).}
\label{tab:datasheet_db}
\footnotesize
\begin{tabular}{llrrr}
\toprule
\textbf{Database} & \textbf{Vertical} & \textbf{Topics} & \textbf{Turns} & \textbf{Evenness} \\
\midrule
\textsc{Apex} & Capital Markets & 7 & 9{,}868 & 0.980 \\
\textsc{Atlas} & Insurance & 5 & 10{,}225 & 0.969 \\
\textsc{Citadel} & Banking & 5 & 10{,}052 & 0.998 \\
\textsc{Compass} & Banking & 8 & 10{,}143 & 0.997 \\
\textsc{Forex} & Capital Markets & 5 & 7{,}423 & 0.972 \\
\textsc{Graviton} & Capital Markets & 7 & 10{,}070 & 0.965 \\
\textsc{Horizon} & Fin.\ Reporting \& Treasury & 5 & 9{,}971 & 0.999 \\
\textsc{Meridian} & Investment Management & 7 & 9{,}931 & 0.982 \\
\textsc{Nexus} & Capital Markets & 4 & 12{,}864 & 0.999 \\
\textsc{Prism} & Fin.\ Reporting \& Treasury & 5 & 12{,}945 & 0.999 \\
\textsc{Pulse} & Banking & 4 & 11{,}618 & 0.999 \\
\textsc{Quasar} & Investment Management & 5 & 12{,}735 & 0.998 \\
\textsc{Sentinel} & Risk \& Compliance & 4 & 12{,}783 & 0.999 \\
\textsc{Stratum} & Investment Management & 7 & 10{,}413 & 0.988 \\
\textsc{Terra} & Alt.\ \& Private-Market Inv. & 4 & 12{,}788 & 1.000 \\
\textsc{Vertex} & Alt.\ \& Private-Market Inv. & 4 & 13{,}031 & 0.999 \\
\midrule
\textbf{Total} & & \textbf{86} & \textbf{176{,}860} & \\
\bottomrule
\end{tabular}
\end{table}

Table~\ref{tab:bucket-dist} gives the distribution of turns by protocol
series.

\begin{figure}[h]
\centering
\begin{minipage}[b]{0.40\textwidth}
  \centering\scriptsize
  \setlength{\tabcolsep}{5pt}
  \renewcommand{\arraystretch}{0.9}
  \begin{tabular}{lrr}
  \toprule
  Series & Turns & \% \\
  \midrule
  M       & 70{,}194 & 39.7 \\
  A       & 12{,}155 & 6.9 \\
  Q       & 62{,}429 & 35.3 \\
  M+A     & 6{,}892  & 3.9 \\
  M+Q     & 17{,}602 & 10.0 \\
  A+Q     & 6{,}839  & 3.9 \\
  M+A+Q   & 746      & 0.4 \\
  \bottomrule
  \end{tabular}
  \captionof{table}{Turns by M/A/Q series. Unlike $\mathrm{fam}(t)$ in
    Eq.~\ref{eq:accept}, M here includes the topic switch M-7 and Q the
    atomic label Q-1, so multi-series rows do not violate that equation.}
  \label{tab:bucket-dist}
\end{minipage}
\end{figure}

\paragraph{Splits.} The test split holds the 2{,}400 highest-scoring
conversations of the second batch by $S(C)$ and is reserved for
evaluation (Section~\ref{subsec:baselines}); the other 10{,}624
conversations form the training data.

\paragraph{Known issues.} The 810 conversations flagged for review are
included. SAR-Verifier verdicts are advisory, so some accepted turns carry
an \texttt{incorrect} verdict, which users can filter on. Stage-2 Correctness scores agree only
moderately with experts ($\alpha=0.53$;
Section~\ref{subsec:stage3}). Schemas fall below the column- and
foreign-key-density targets, and only one schema's declared-key join
graph is fully connected (Definition~\ref{def:admissibility}). 24.4\% of answerable turns have no SAR verdict. All conversations are in
English.

\paragraph{Repairs before release.} Four defects found after validation
are repaired in the released copy by a script that leaves the generated
sessions untouched. (i) 699 gold queries (0.44\%) anchored on the wall
clock, for example through \texttt{date('now')}, against the generator's
instructions; each anchor is replaced by the latest date in the
event-date columns the query references, and the query is re-executed.
The 483 that then pass all their test cases are kept, and the other 216
are excluded. (ii) 74 answerable gold queries are constant stubs that
reference no table, and are excluded. (iii) Tier labels are removed from
the 2{,}045 non-answerable turns that carried one, 321 of them
non-canonical. (iv) Every conversation receives a unique identifier from
its batch and chat identifier, since 1{,}122 chat identifiers recur
across batches 4 to 7. Excluded turns stay in their conversations as
context but are not scored. In the test split, the 215 affected
answerable turns and their red-team variants are left out of every
reported metric, because the baselines were run before the repair.

\paragraph{Collection process.} Conversations were generated in seven
batches by the seeded planner and the \texttt{openai/gpt-oss-120b} generator of Section~\ref{sec:benchmark}; 14{,}400 were generated and 13{,}024 accepted
(Table~\ref{tab:batches}), at an estimated \$0.011 per question-SQL pair.

\paragraph{Preprocessing and labelling.} Every conversation passed through
the Validation Funnel (Section~\ref{sec:validation}). Protocol tags and
complexity tiers are computed deterministically from the stored session,
and Stage-2 scores come from deterministic checks and \texttt{google/gemma-4-31B-it} judges whose
prompts are in Appendix~\ref{app:sar_prompts}.

\paragraph{Uses.} \textsc{Finch 2.0} is intended for benchmarking
conversational text-to-SQL systems and for studying when they answer, ask,
or refuse. It is not intended to certify production financial systems,
and the test split should not be used for training.

\paragraph{Distribution and maintenance.} The dataset, the generation
and validation code, and the agent evaluation framework will be released
upon acceptance, with errata and new versions tracked in the release
repository. A leaderboard on the test split is planned after acceptance.

\end{document}